\documentclass[pdflatex,sn-mathphys-num]{sn-jnl}

\usepackage{graphicx}%
\usepackage{multirow}%
\usepackage{amsmath,amssymb,amsfonts}%
\usepackage{amsthm}%
\usepackage{mathrsfs}%
\usepackage[title]{appendix}%
\usepackage{xcolor}%
\usepackage{textcomp}%
\usepackage{manyfoot}%
\usepackage{booktabs}%
\usepackage{algorithm}%
\usepackage{algorithmicx}%
\usepackage{algpseudocode}%
\usepackage{listings}%
\usepackage[most]{tcolorbox}
\tcbuselibrary{listings,breakable}
\usepackage{makecell}
\usepackage{graphicx}
\usepackage{longtable}
\usepackage{array}

\theoremstyle{thmstyleone}%
\theoremstyle{thmstyletwo}%

\theoremstyle{thmstylethree}%

\begin{document}
\title[Article Title]{UniEM: A unified framework for scalable quantitative analysis of electron microscopy images}


\author[1]{\fnm{Yiming} \sur{Li}}\email{li641686395@gmail.com}\equalcont{These authors contributed equally to this work.}

\author*[1]{\fnm{Nan} \sur{Wang}}\email{wangnan01@dp.tech}
\equalcont{These authors contributed equally to this work.}

\author[1]{\fnm{Siyuan} \sur{Zhang}}\email{zhangsiyuan@dp.tech}
\equalcont{These authors contributed equally to this work.}

\author[1]{\fnm{Jiatian} \sur{Chen}}\email{22375015@buaa.edu.cn}

\author[1]{\fnm{Huihan} \sur{Wang}}\email{wang2003huihan@gmail.com}

\author[1]{\fnm{Chuanxun} \sur{Fu}}\email{fcxx@pku.edu.cn}

\author[1]{\fnm{Zhiyi} \sur{Xia}}\email{xiazhiyi@dp.tech}

\author[1]{\fnm{Guolin} \sur{Ke}}\email{kegl@dp.tech}

\author*[1]{\fnm{Yanhui} \sur{Hong}}\email{hongyanhui@dp.tech}

\affil*[1]{\orgname{DP Technology}, \orgaddress{\postcode{100089}, \state{Beijing}, \country{China}}}


\abstract{
Electron microscopy (EM) enables direct observation of microstructures that govern material properties, but large-scale quantitative analysis remains limited by scarce instance-level annotations, heterogeneous imaging conditions and complex microstructural variations. Here we present UniEM, a unified framework that extends large-scale EM data curation into controllable synthetic supervision and generalizable instance segmentation. We expand our previously established EM dataset to approximately 10,000 instance-annotated images and construct a benchmark of 1,300 micrographs.
Building on this resource, EMGen, a controllable diffusion framework, jointly generates electron micrographs, instance masks and flow maps, producing more than 200,000 structurally aligned image--label pairs with controllable morphology, density, texture and imaging style. These data are used to scale EMSeg from a flow-based segmentation baseline into a generalist model for dense and heterogeneous microstructures. We show that this shared instance representation supports improved segmentation across diverse EM distributions and data-efficient adaptation to previously unseen scenarios without instance annotations. Beyond segmentation accuracy, UniEM reproduces selected quantitative measurements from 20 published EM studies and supports few-shot specialization to distinct characterization tasks, including whisker-tip thickness and surface-crack analysis. These results establish a scalable approach to quantitative electron microscopy by combining structurally consistent synthetic supervision with a transferable instance-level representation. The code is available at \url{https://github.com/dptech-corp/UniEM}.}

\keywords{Electron microscopy, Instance segmentation, Synthetic data, Microstructural characterization}



\maketitle

\section{Introduction}\label{intro}

Electron microscopy (EM) provides direct access to the microstructural features that govern material properties, degradation and failure mechanisms~\cite{brandon2013microstructural,callister2022fundamentals,goldstein2017scanning,durmaz2021deep}. Quantitative measurements of particles, precipitates, pores, interfaces and defects are essential for establishing processing--structure--property relationships by revealing phase distributions, transport pathways and damage evolution~\cite{choudhary2022recent, stuckner2022microstructure, akers2021rapid,ju2021macro}. 
However, extracting such object-level descriptors from EM images remains largely dependent on manual annotation or material-specific image-processing pipelines, which are difficult to transfer across diverse materials and imaging conditions~\cite{stuckner2022microstructure, akers2021rapid, rettenberger2024uncertainty,durmaz2021deep}. 
With the rapid growth of automated experiments and high-throughput microscopy, scalable and reproducible extraction of microstructural information from EM images has become a critical bottleneck in materials characterization~\cite{choudhary2022recent,akers2021rapid,jamali2026thinking,kalinin2023machine,kandel2023demonstration}.

Deep learning has substantially advanced automated analysis of electron micrographs, enabling segmentation and quantitative characterization of selected material systems, including nanoparticles, microplastics and densely distributed structures~\cite{okunev2020nanoparticle, aversa2018first, yildirim2021bayesian, horwath2020understanding, rettenberger2024uncertainty,rettenberger2025leveraging,shi2022automatic}. However, most existing approaches remain specialized solutions developed for individual materials, morphologies or imaging conditions, limiting their ability to generalize across the diversity of real-world EM data. A central obstacle is the absence of large-scale, instance-resolved datasets and standardized benchmarks for materials microscopy. Unlike biological microscopy, where community-driven resources have supported the development of foundation segmentation models—such as uSAM~\cite{archit2025segment}, CellSAM~\cite{marks2025cellsam} and Cellpose-SAM~\cite{pachitariu2025cellpose}, materials EM still lacks comparable datasets for learning transferable representations and enabling objective evaluation. This gap arises from the difficulty of constructing open EM resources, which requires costly data acquisition, expert-level annotation and often involves restrictions related to intellectual property and data sharing~\cite{shi2022u,ma2021data,opatz2025sharing}. The challenge is compounded by the intrinsic heterogeneity of materials EM. Microstructures evolve with composition, synthesis and processing history, environmental exposure and degradation state, while their appearance is additionally affected by microscope configuration, magnification and sample preparation protocols. Individual micrographs may contain densely packed objects with irregular morphologies, weak boundaries, broad size distributions and complex textures, causing models trained on limited datasets to degrade under distribution shifts. In our previous study~\cite{wang2025em3m}, we systematically compared instance segmentation paradigms for heterogeneous EM images and found that flow-based representations~\cite{stringer2021cellpose,pachitariu2025cellpose} were more suitable for dense and morphologically complex microstructures than detection- or query-based approaches. These findings indicate that advancing materials EM analysis requires not only improved segmentation strategies, but also scalable approaches for constructing diverse and reliable supervision.

Synthetic data provide a potential route to expand instance-level supervision beyond the limits of manual annotation. Previous studies have demonstrated the utility of rendering, simulation and generative approaches for segmentation of agglomerated particles, nanowires and atomic-resolution nanoparticles using synthetic training data~\cite{ruhle2021workflow, lin2022deep, rangel2024robust, possart2025addressing,kharin2020deep}. However, image-only synthesis, including our previous work EM3M~\cite{wang2025em3m}, lacks the instance-level annotations required for segmentation training. Existing mask-to-image methods~\cite{controlnet,labs2025flux,sd3} provide paired data but often suffer from image--mask misalignment, particularly in dense scenes. A scalable data engine must therefore jointly generate diverse EM images and structurally consistent instance annotations to support transferable segmentation and quantitative analysis.
Here we present UniEM, an integrated framework for scalable and data-efficient quantitative analysis of electron microscopy images. UniEM establishes a complete pipeline spanning dataset construction, controllable synthetic data generation and generalizable instance segmentation. We first curate approximately 10,000 scientifically selected real EM images with instance-level annotations and construct a standardized benchmark containing 1,300 annotated images for evaluation.
To overcome the limitations of image-only generation, we develop EMGen, a controllable diffusion framework that jointly synthesizes EM images, instance masks and flow maps through cross-modal alignment, producing more than 200,000 structurally consistent image--label pairs.
These real and synthetic data are used to scale EMSeg, a DINOv3-based~\cite{simeoni2025dinov3}, flow-formulated generalist segmentation model for dense and heterogeneous microstructures.
We show that UniEM improves segmentation under limited-data and distribution-shift conditions, including scenarios entirely absent from training, and that synthetic-data-assisted fine-tuning enables rapid adaptation to previously unseen materials and imaging modalities. Beyond segmentation accuracy, we demonstrate that UniEM reproduces selected quantitative measurements from 20 published EM studies and supports few-shot specialization for challenging characterization tasks, including whisker-tip thickness and surface-crack quantification. Together, UniEM establishes a data-centric, reproducible pathway toward scalable, AI-assisted quantitative characterization across the diversity of materials electron microscopy.

\section{Results}\label{results}

\subsection{EMDataset}

\begin{figure}[h]
\centering
\includegraphics[width=\textwidth]{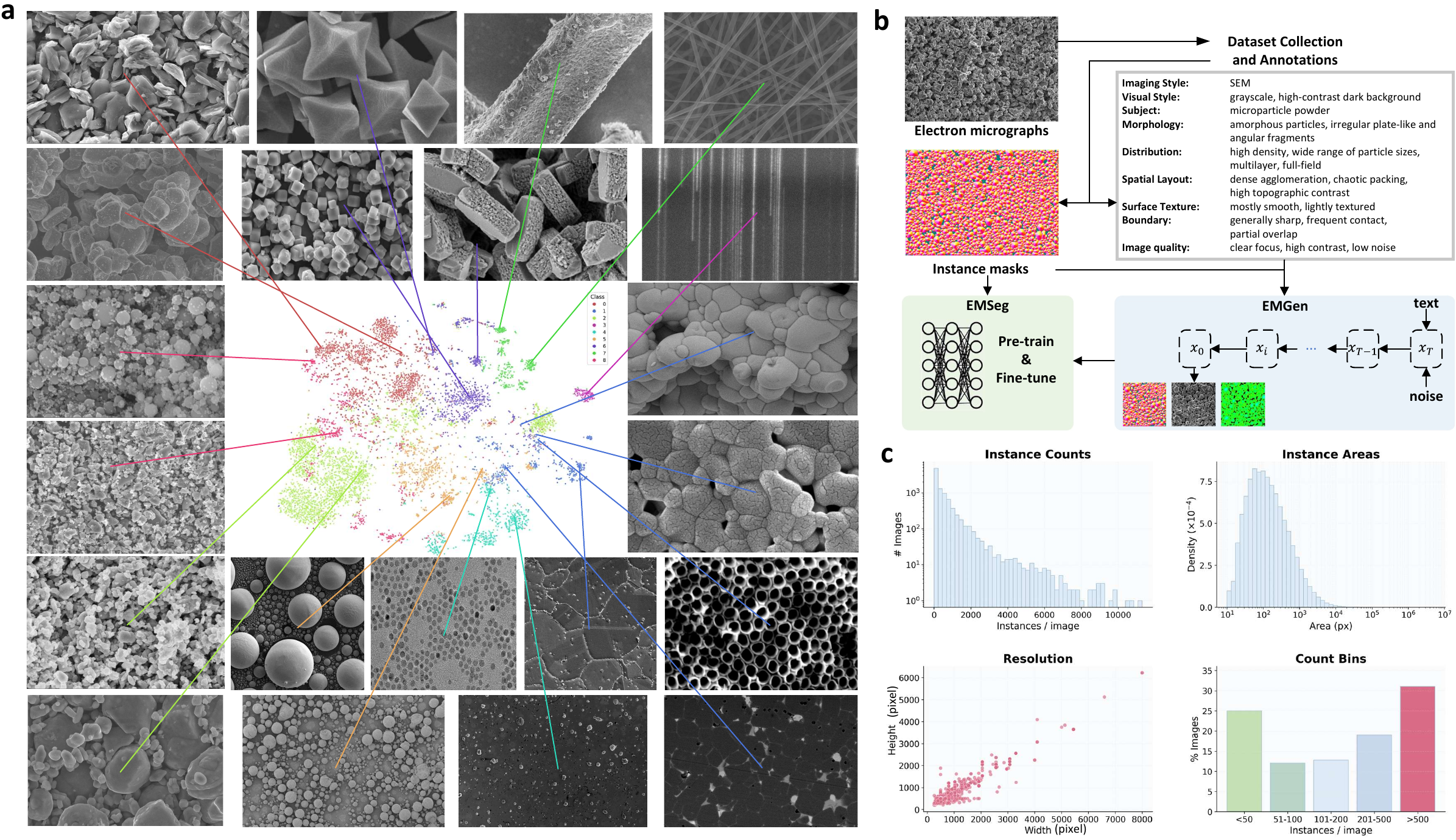}
\caption{
\textbf{a,} K-means clustering of the curated EM dataset into 9 broad visual groups, with representative micrographs illustrating its structural and morphological diversity. These clusters capture variations in particle morphology, spatial organization, and imaging appearance.
\textbf{b,} the samples of images, instance map annotations in flow map style, and text annotations, while showing the pipeline of EMDataset, EMGen, and EMSeg. \textbf{c,} statistics on dataset-related attributes, including the number of instances, instance areas, image resolution, etc.}\label{fig:dataset}
\end{figure}

\noindent
\textbf{Data sources and composition.} \quad
Building on our previous EM3M dataset~\cite{wang2025em3m}, we followed the same data collection, curation, and annotation pipeline while further expanding the dataset in scale and diversity. Electron micrographs were collected from complementary sources, including academic and industrial collaborations, newly acquired experimental images, public microscopy repositories, and screened web resources. The expanded dataset comprises approximately 10,000 instance-annotated images across 103 microstructural scenarios, spanning diverse material systems, processing conditions, and imaging modalities, primarily scanning electron microscopy (SEM) and transmission electron microscopy (TEM). All samples underwent the established quality-control procedures, including deduplication, artifact removal, and expert-assisted annotation.

Fig.~\ref{fig:dataset}b presents representative electron micrographs together with their flow maps and structured textual descriptions, illustrating how the annotated samples are incorporated into the training of EMGen and EMSeg. Considering the pretraining data of the text encoder in EMGen, the textual descriptions lean more toward visual terms rather than materials science terms.
Motivated by the strong performance of flow-based instance segmentation on dense microstructures~\cite{wang2025em3m}, we constructed flow-map labels in addition to instance maps. Each flow map is represented as a three-channel image, with two channels encoding the horizontal and vertical flow components and the third encoding the binary foreground mask (Sec.~\ref{sec:method-data}). Structured textual descriptions provide an attribute-wise representation of each image. We developed a semi-automated annotation pipeline based on Gemini 3.1 Pro~\cite{google2026gemini31proapi} and GPT-5.5~\cite{openai2026gpt55}, in which the two models independently describe each image across multiple predefined visual attributes (Sec.~\ref{sec:app-prompt}). Fig.~\ref{fig:dataset}c summarizes the distributions of image resolution, instance area, and instance count. The curated real-image collection was subsequently augmented with image--label pairs generated by EMGen, and the combined real and synthetic data provided training resources for EMSeg. 

\bigskip \noindent
\textbf{Benchmark EM-Common.}
We organize the curated dataset into a hierarchical benchmark EM-Common for reproducible evaluation of instance segmentation in electron microscopy images of various materials.  EM-Common contains 1,300 images in total, including 600 releasable images (46.2\%) and 700 restricted-access images (53.8\%), all annotated with instance-level masks and structured image-level attributes under a consistent protocol. 
By providing fully annotated real micrographs in a field that has often relied on proprietary industrial datasets or synthetic images, the releasable subset provides an openly distributable benchmark for reproducible comparison, while the restricted-access subset evaluates how well the model fits realistic microstructures under practical industrial conditions. Segmentation performance was primarily evaluated using average precision at intersection-over-union thresholds of 0.5, 0.7 and 0.9 ($\mathrm{AP}_{50}$, $\mathrm{AP}_{70}$ and $
  \mathrm{AP}_{90}$, respectively).

\subsection{UniEM}

\begin{figure}[!htp]
\centering
\includegraphics[width=\textwidth]{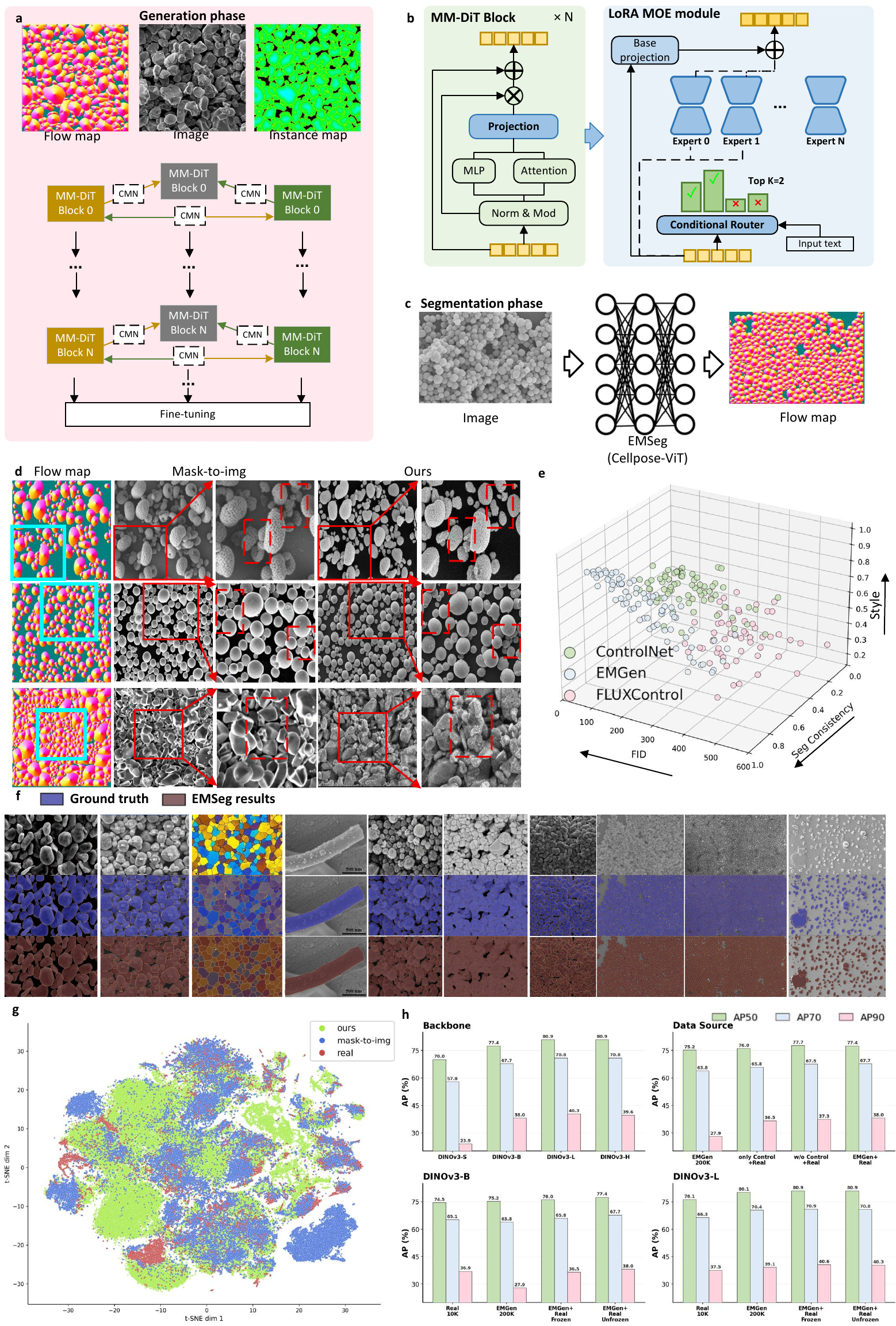}
\caption{Performance and mechanism of UniEM for paired EM generation and segmentation.}
\label{fig:main}
\end{figure}

\textit{Fig.~\ref{fig:main} Caption: \textbf{a,} Schematic illustration of the conditional multimodal normalization (CMN) module in EMGen. During generation, image, mask and flow-map branches exchange structural information through condition-guided feature normalization, enabling coordinated synthesis of visual textures and instance-level structural representations.
\textbf{b,} Architecture of the LoRA-MoE module. With structured attribute conditions,
LoRA-MoE was introduced to support attribute-conditioned routing and compositional control, allowing the model to recombine material-, morphology-, and appearance-related factors for controllable EM synthesis.
\textbf{c,} Representative segmentation results produced by EMSeg on challenging EM images, demonstrating accurate separation of dense microstructural instances with diverse sizes, textures and boundary conditions.
\textbf{d,} Visual comparison between mask-to-image-style generation methods and our EMGen framework. Compared with conventional mask-conditioned generation, EMGen better preserves the correspondence between generated image structures and segmentation labels, reducing contour misalignment and spurious boundary artifacts.
\textbf{e,} Quantitative comparison of different generative methods with FID, segmentation consistency, and style similarity. EMGen achieves the best overall performance, indicating improved image realism, structural consistency, and style fidelity.
\textbf{f,} Visual samples of segmentation results in red mask and the ground truth in blue mask.
\textbf{g,} t-SNE visualization of feature distributions across real and synthetic datasets. The generated samples closely follow the distribution of real EM images while expanding its coverage, suggesting that EMGen can both approximate and enrich the real-data manifold.
\textbf{h,} Segmentation performance of EMGen variants built on different generative backbones under multiple dataset settings and model settings. ``only (or w/o) control'' means whether to add ControlNet-style (mask-to-image) samples into the synthetic dataset. The results show that the synthetic dataset consistently improves segmentation performance.}

UniEM couples two complementary components: EMGen scales structurally aligned supervision beyond the limits of manual annotation, whereas EMSeg converts this large-scale supervision into a generalist instance segmentation model for dense and heterogeneous electron micrographs.
Together, the two components form a scalable learning pipeline in which synthetic data expand the training distribution and high-quality real data anchor the model to experimentally observed microstructures.

To efficiently produce structure-aware image–mask pairs, we developed EMGen, a diffusion-based framework for text-driven synthesis of paired EM images and segmentation masks. EMGen ensures the reliability and quality of the generated data through three key components: multi-stream generation, modality alignment, and mixture of experts (MoE) (Fig.~\ref{fig:main}a, b). We observed that conventional mask-to-image pipelines~\cite{controlnet, labs2025flux} frequently suffer from contour misalignment between the generated mask and image, particularly in dense scenes (red box in Fig.~\ref{fig:main}d). Such low-quality paired data can in turn impair the training of downstream segmentation models. To address this issue, EMGen adopts a three-branch generative architecture~\cite{tide}. Starting from a pretrained diffusion backbone~\cite{zimage}, a three-stage fine-tuning~\cite{ruiz2023dreambooth, hu2021lora} is conducted with the image generator, mask generator, and flow-map generator with partially shared parameters. During both training and inference, features from the three branches are aligned through a conditional multi-modality normalization (CMN) module, which preserves the correspondence between visual structures and instance masks throughout generation and reduces spurious edge hallucinations that would otherwise compromise downstream segmentation performance.
To further enhance controllability and compositionality, we trained a conditional mixture-of-experts (MoE) module~\cite{zhang2026enabling}, in which the feed-forward layers in the attention blocks are replaced by multiple experts. Structured attribute information is used as the routing condition to select appropriate experts, introducing stronger capabilities for attribute-conditioned routing, attribute-level control, and compositional control.



At inference time, given an input text prompt, EMGen generates a plausible EM image from Gaussian noise through $T=25$ denoising steps. By modifying the structured prompts, we can control material category, particle morphology, density, texture, and visual appearance (\ref{fig:novel_generation_examples}). For challenging cases, such as highly dense scenes and novel morphology synthesis, we further improve robustness by oversampling dense images, applying targeted augmentation to attributes such as color and density, and using structured prompt dropout to support incomplete or recombined conditions.


To translate large-scale synthetic supervision into a broadly applicable analysis
model, we developed EMSeg (Fig.~\ref{fig:main}c), a flow-based instance segmentation
model designed for dense and heterogeneous electron micrographs. Rather than treating
segmentation solely as a downstream evaluation of synthetic data, EMSeg constitutes
the analysis component of UniEM, converting heterogeneous microstructures into
instance-level representations that can be directly used for quantitative characterization.
EMSeg builds on the Cellpose flow formulation~\cite{stringer2021cellpose}, motivated by our previous
observation~\cite{wang2025em3m} that flow-based representations are particularly effective for dense EM scenes containing large numbers of touching and morphologically diverse instances.
This advantage mainly comes from their pixel-wise flow representation, which directly aggregates local gradients into object instances and avoids the proposal matching or fixed-query limitations that often arise in ultra-dense scenes.
\textcolor{black}{To better adapt the framework to EM data, we introduce several practical modifications. Specifically, we remove the built-in size model to accommodate the large scale variation of microstructural instances, adopt scale-robust data augmentation to improve generalization across magnifications and particle sizes, enable distributed training with large-resolution inputs to preserve fine boundary details, and strengthen the backbone representation for complex textures and weak-contrast regions.}
These adaptations allow EMSeg to scale from large synthetic pretraining to
high-resolution real-data fine-tuning, providing a generalist segmentation model
for heterogeneous materials electron microscopy.


We evaluated EMGen against two representative mask-to-image baselines, ControlNet~\cite{controlnet} and FLUXControl~\cite{sd3,labs2025flux}, on our EMDataset and benchmark EM-Common (Fig.~\ref{fig:main}d,e). Qualitative comparisons show that EMGen generates more realistic microstructures with complex textures, dense particles, and diverse morphologies, while maintaining better image--mask alignment. We further assessed generation quality across different material categories using three metrics: FID~\cite{fid}, segmentation consistency, and style similarity. Segmentation consistency measures the fraction of the total particle area belonging to correctly matched instances ($\mathrm{IoU}>0.5$), based on segmentation results independently obtained from the generated images and corresponding flow maps via a pretrained segmentation model. Style similarity is calculated as the mean feature similarity between generated images and real images from the corresponding scenarios, using a pretrained feature extractor. EMGen achieves the best overall performance, demonstrating improved image quality, structural consistency, and style fidelity. The t-SNE visualization~\cite{tsne} (Fig.~\ref{fig:main}g) further shows that EMGen generates fewer outliers and more closely approximates the real-image feature distribution, providing reliable and diverse synthetic supervision for downstream segmentation.

EMGen can generate large-scale synthetic datasets whose distribution closely matches that of real EM images (Fig.~\ref{fig:main}g), which has important implications for the current EM research ecosystem. Large volumes of high-confidence labeled data substantially reduce the cost of exhaustive manual annotation, allowing subsequent researchers to train baselines directly on our released dataset and thereby lowering the data barrier for the field.
The scalable generation of structurally aligned image--label pairs also reduces
dependence on exhaustively annotated or non-shareable real data.


The qualitative results in Fig.~\ref{fig:main}f show that EMSeg consistently resolves individual instances across microstructures with substantial variations in density, size, morphology, texture and boundary contrast. Importantly, the same flow-based representation is applicable across these visually heterogeneous scenes, supporting its use as a common instance-level representation for quantitative EM analysis.
We next examined whether large-scale synthetic supervision can systematically
scale EMSeg rather than merely augment a fixed training set.
As shown in Fig.~\ref{fig:main}h, segmentation performance increased with model
capacity, indicating that larger visual encoders can more effectively exploit the
expanded synthetic training distribution.
Across the evaluated architectures, the most effective strategy was large-scale
synthetic pretraining followed by full-model fine-tuning on a substantially smaller
set of high-quality real images. This result suggests that synthetic supervision can
provide the scale required for representation learning, whereas real data primarily
serve to anchor the learned representation to experimentally observed image distributions.
Together, these results show that EMGen is not only a source of additional training
samples: by expanding the scale and diversity of supervision, it enables EMSeg to
learn a more transferable instance representation across heterogeneous EM images.

We further found that combining filtered samples from complementary generators provided broader distributional coverage than using any single generator.
Notably, adding filtered ControlNet-style (mask-to-image) samples to the synthetic training set further improved performance relative to the ``EMGen w/o Control'' setting (see Synthetic-data filtering in Sec.~\ref{sec:method-EMGen} for details).
The second row of Fig.~\ref{fig:main}h compares these data strategies across different model architectures.
We therefore constructed the final synthetic training set using multiple generative backbones, with all samples filtered for both appearance and structural consistency. This increased diversity further improved EMSeg performance.

\subsection{Application}
We further evaluate the generality of UniEM through three complementary benchmarks: EM-Novel, EM-Paper, and EM-Special, covering adaptation to unseen distributions, transfer across published quantitative analyses, and few-shot specialization to challenging microstructures, respectively. All three benchmarks are constructed independently of EM-Common, with no overlapping images or evaluation samples. Together, these experiments examine whether a common instance-level representation can support quantitative EM analysis beyond the distributions, materials, and object types encountered during model development.



\begin{figure}[!htp]
\centering
\includegraphics[width=\textwidth]{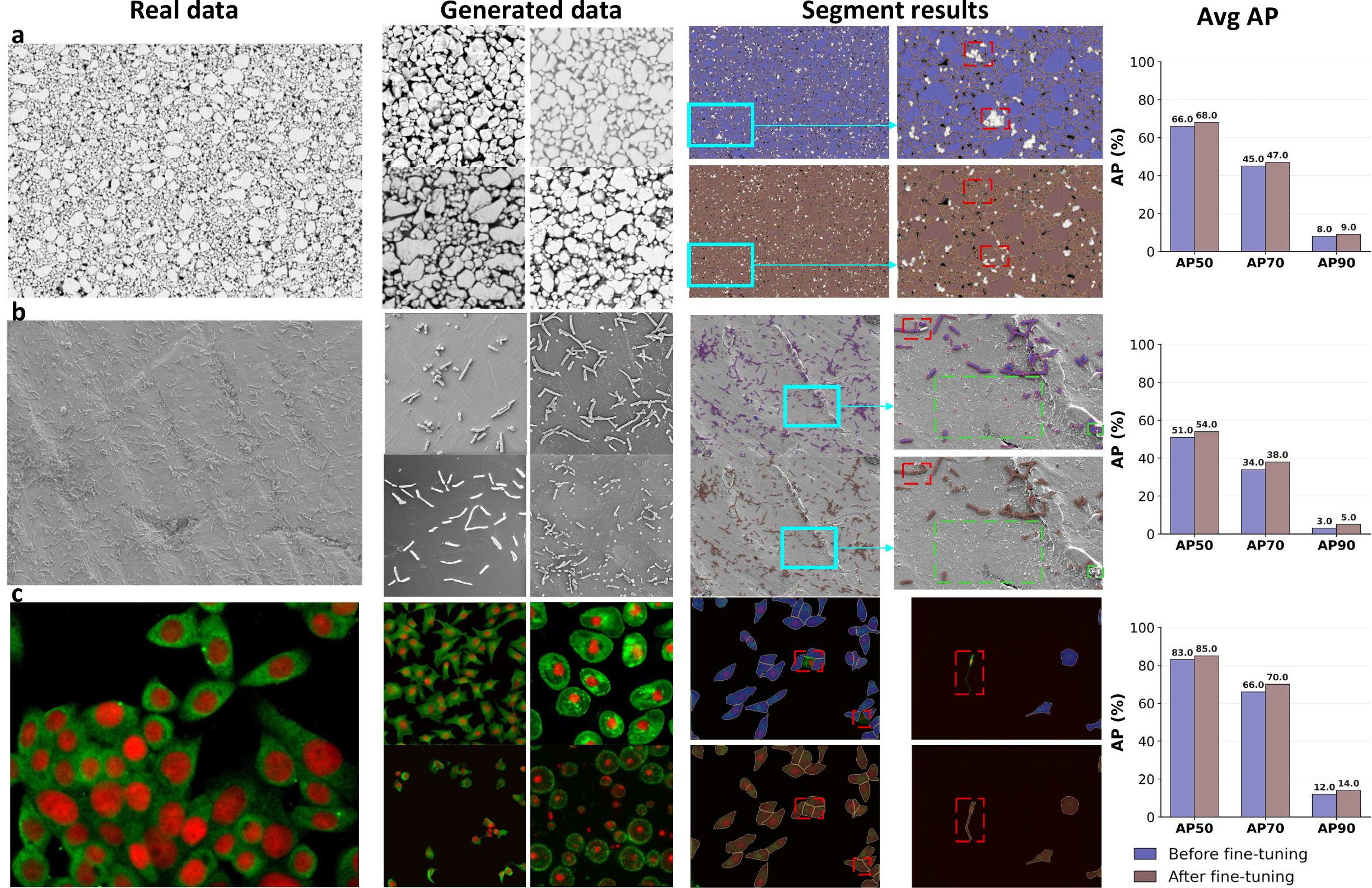}
\caption{UniEM in Novel Distributions: Style-Matched Data Generation and Segmentation Fine-Tuning. \textbf{a,} the samples of lithium iron phosphate cross-sections. \textbf{b,} the samples of an open-access bacteria dataset. \textbf{c,} the samples of an open-access cell dataset. We show the real data, generated data, segmentation results after fine-tuning, and the average AP of all three scenarios.}
\label{fig:zeroshot}
\end{figure}

\subsubsection{EM-Novel: Adaptation to Unseen Scenarios}

Large-scale synthetic pretraining equips EMSeg with a broad representation of diverse EM microstructures, yet adapting to new materials and imaging conditions remains challenging when annotations are unavailable or prohibitively expensive to obtain. To address this setting, we investigate annotation-free adaptation through synthetic-data-assisted fine-tuning, in which EMGen generates labeled training samples conditioned on textual descriptions of the target domain. Unlike conventional supervised adaptation, this approach requires no real image annotations.

We evaluated this capability on \textbf{EM-Novel}, comprising three previously unseen scenarios excluded from the original EMGen and EMSeg training sets: lithium iron phosphate cross-sections, an open-access bacterial dataset~\cite{pubdt_bacteria}, and an open-access cell dataset~\cite{stringer2021cellpose}. We first evaluated the pretrained EMSeg on real data to establish a baseline. Unlabeled target images were then used solely to extract structured textual descriptions, which guided EMGen in synthesizing image--mask pairs with similar morphology and imaging appearance for fine-tuning EMSeg.
The target images were used to derive textual conditions for synthetic data generation but were not directly included in the EMSeg training set.
Thus, the experiment assesses image-informed, annotation-free adaptation rather than direct supervised fine-tuning on real data.


As shown in Fig.~\ref{fig:zeroshot}, synthetic-data-assisted adaptation consistently improved segmentation performance across all three unseen scenarios and reduced both false positives (green box in Fig.~\ref{fig:zeroshot}) and false negatives (red box in Fig.~\ref{fig:zeroshot}). Importantly, this experiment extends the role of synthetic data beyond conventional dataset augmentation: large-scale synthetic pretraining provides broad initial coverage of the EM appearance space, whereas target-conditioned generation enables further adaptation when the test distribution deviates substantially from the training data.


EMGen can further recombine structured attributes, including morphology, density, color, texture, and imaging style, to synthesize microstructures beyond the original training distribution (Appendix Fig.~\ref{fig:novel_generation_examples}). These novel combinations expand the diversity of instance shapes, boundaries, and spatial arrangements, providing richer supervision for EMSeg. Such compositional data augmentation strengthens the generalization of the segmentation model to previously unseen EM scenarios.

\subsubsection{EM-Paper: Generalization to Published Quantitative Analyses}

\begin{figure}[!htp]
\centering
\includegraphics[width=\textwidth]{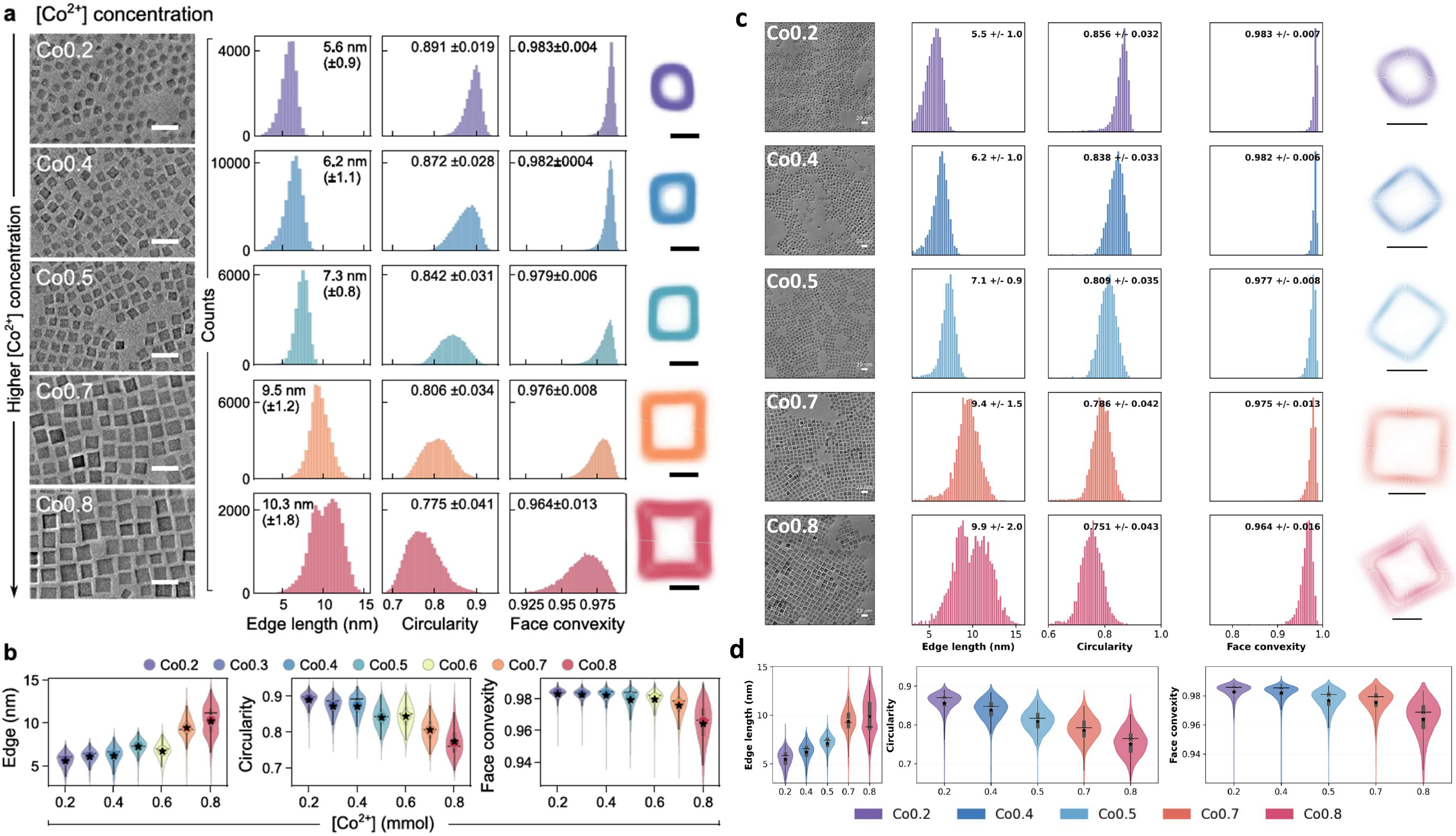}
\caption{
Validation of UniEM for reproducing quantitative analyses from published EM study\cite{paper1}.
\textbf{a,b,} Representative EM images and reported analysis results from \textit{Fig. 3 of the original publication} under different concentration conditions. 
\textbf{c,d,} Corresponding segmentation and quantitative analysis results generated by our framework, demonstrating the capability of UniEM to reproduce published microstructural characterization results.
}
\label{fig:paper1}
\end{figure}

\begin{figure}[!htp]
\centering
\includegraphics[width=\textwidth]{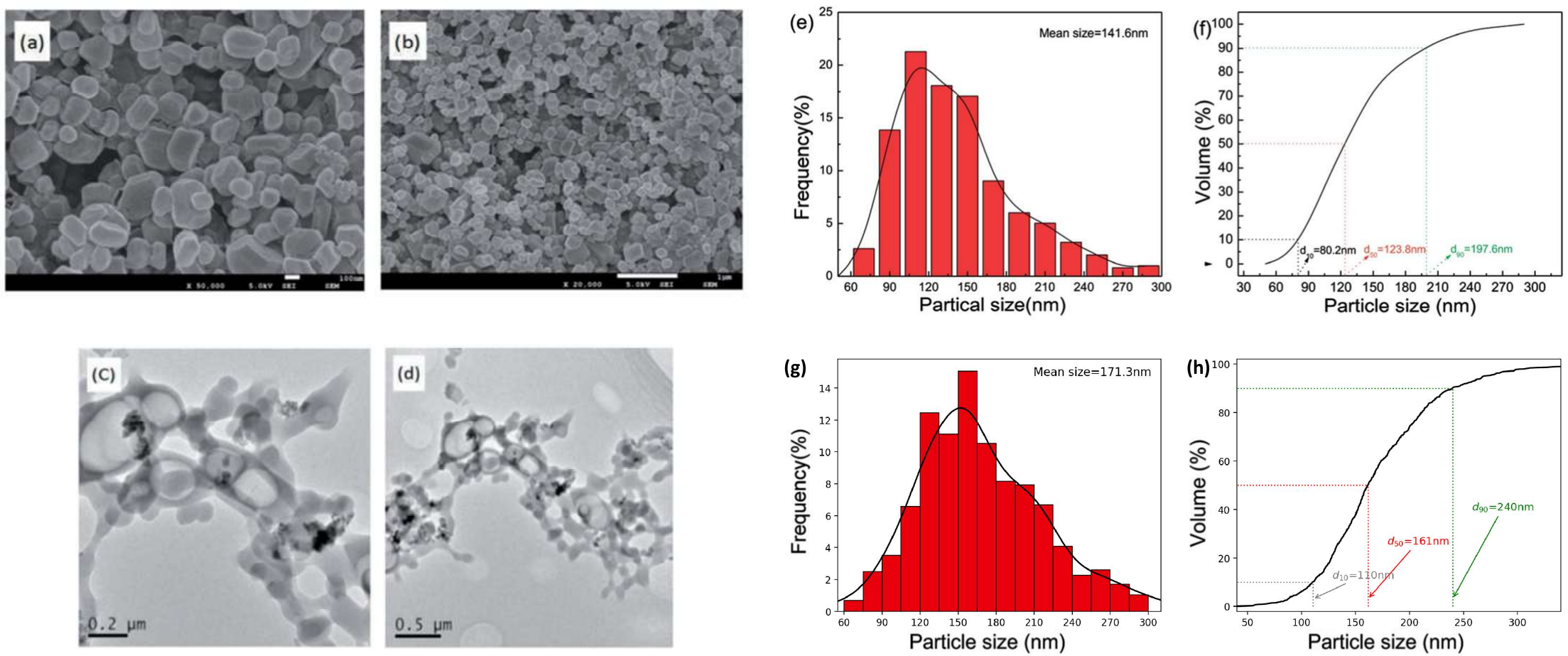}
\caption{
Validation of UniEM for reproducing quantitative analyses from published EM studies\cite{paper9}.
\textbf{a, b, c, d} Representative EM images from \textit{Fig. 3 of the original publication}. 
\textbf{e, f} Representative reported analysis results from \textit{Fig. 3 of the original publication}. 
\textbf{g, h} Corresponding quantitative analysis results generated by our framework, demonstrating the capability of UniEM to reproduce published microstructural characterization results.
}
\label{fig:paper2}
\end{figure}

To assess whether our framework can support real scientific workflows, we constructed a benchmark \textbf{EM-Paper} by reproducing selected segmentation-derived measurements reported in published EM studies. 
Specifically, EM-Paper covers 20 published studies and 601 representative electron micrographs with ground-truth annotations or manually analyzed conclusions.
For quantitative evaluation, we considered 147 paper-derived analysis metrics, which cover morphological measurements (e.g., particle size, aspect ratio, roundness, and circularity), segmentation accuracy, and subjective conclusions from statistical distributions and trends.
Our framework achieved an overall agreement rate of 80.95\%, with consistency defined as a relative error below 25\% for numerical metrics or agreement with the original conclusions for subjective assessments. Detailed results are provided in Appendix.
Four representative studies~\cite{paper1,paper9,paper8,paper11} are illustrated in Fig.~\ref{fig:paper1}, Fig.~\ref{fig:paper2}, Fig.~\ref{fig:paper3}, and Fig.~\ref{fig:paper4}, comparing published micrographs and morphological distributions with those reproduced by UniEM. The reproduced measurements, distributions, and subjective conclusions are largely consistent with the original studies, supporting the applicability of a unified segmentation framework to diverse quantitative EM analyses.


Fig.~\ref{fig:paper1} and Fig.~\ref{fig:paper2} present representative images from the original papers~\cite{paper1,paper9}, the corresponding reported analysis results, and the results reproduced by our framework. Overall, our reproduced analyses closely match the original paper-level measurements and lead to largely consistent conclusions. The remaining discrepancies mainly arise from the reduced resolution of published figures, occlusion by figure labels or annotations, and differences between our standardized pipeline and the post-processing procedures used by the original authors. 

The significance of EM-Paper lies in testing whether a shared segmentation-based representation can support heterogeneous quantitative analyses without redesigning the underlying model for each material system. Across the evaluated studies, the same UniEM pipeline was used to convert electron micrographs into measurable instances, from which study-specific morphological statistics were subsequently derived. The reproduced distributions and trends were largely consistent with those reported in the source studies, supporting the use of instance segmentation as a common intermediate representation for quantitative EM characterization.

\subsubsection{EM-Special: Small-scale Specialization to Special Structures}

\begin{figure}[!htp]
\centering
\includegraphics[width=\textwidth]{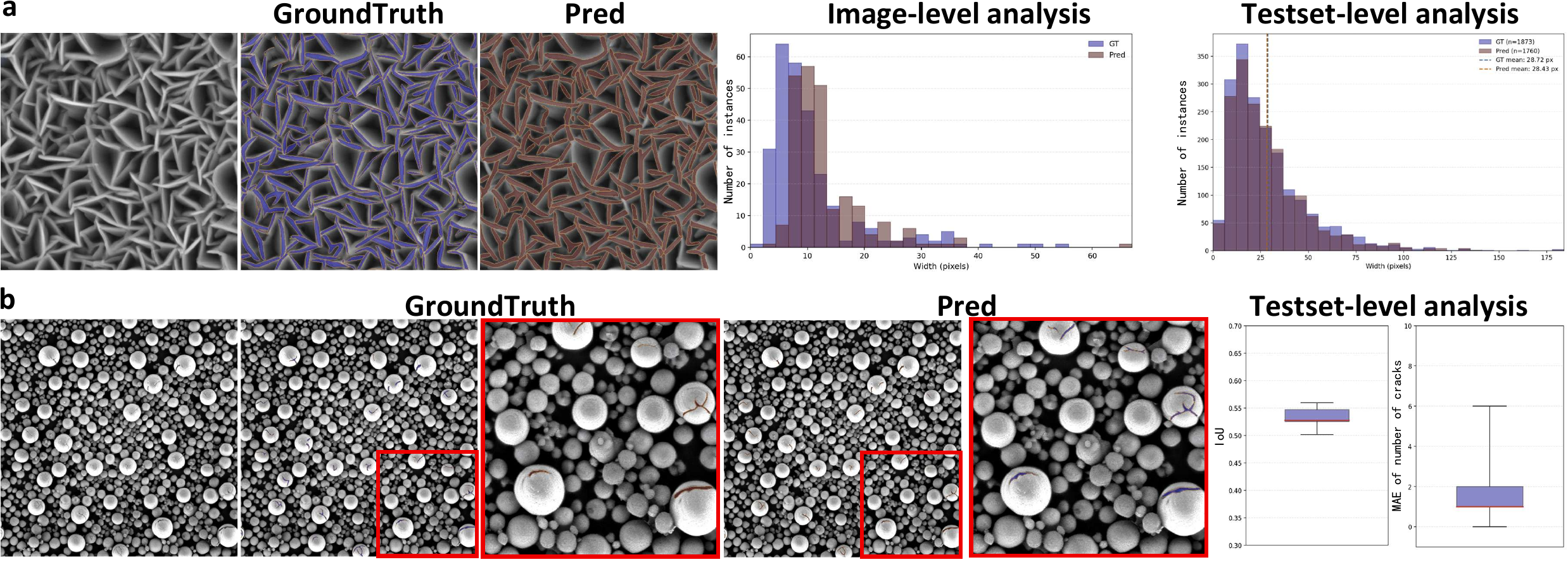}
\caption{UniEM in special structures analysis, such as \textbf{a,} the measurement of whisker-tip thickness, and \textbf{b,} the quantification of surface cracks on spherical particles.
We show the real data, ground truth, segment results after fine-tuning, and the analysis of these scenarios.}
\label{fig:special}
\end{figure}

 A generalist model should provide a useful initialization not only across imaging 
distributions, but also for structures that differ from those dominating its original 
training data. We therefore further evaluated whether UniEM can be efficiently fine-tuned on limited small-scale datasets for specialized characterization tasks. Thus, we constructed benchmark \textbf{EM-Special}, consisting of the measurement of whisker-tip thickness in Fig.~\ref{fig:special}a and the quantification of surface cracks on spherical particles in Fig.~\ref{fig:special}b. We report the set-level counting-error distribution for cracked spheres, the IoU distribution for crack segmentation, and the measured thickness distribution of whisker tips. UniEM accurately recovered the target structures, and the resulting statistical distributions were consistent with those derived from manual annotations. For whisker tips, the predicted masks reproduced the measured thickness distribution, whereas for cracked particles, the model recovered both crack segmentation and test-set-level counting statistics.
The successful adaptation from particle-like instances to elongated tips and thin surface cracks suggests that EMSeg learns transferable structural features rather than a representation restricted to a single particle morphology. UniEM can therefore serve as a general starting point for customized EM characterization, with task-specific annotations used primarily to define the structures and measurements of interest.

Taken together, EM-Novel, EM-Paper, and EM-Special demonstrate three complementary forms of generality: transfer across imaging distributions, reuse of a common instance representation across quantitative analysis protocols, and few-shot specialization to previously unseen structures. These results position UniEM not as a task-specific segmentation pipeline, but as a scalable and adaptable framework for instance-level quantitative analysis across heterogeneous electron microscopy data.

\section{Discussion}
Materials electron microscopy has long relied on manual measurement or analysis pipelines tailored to specific materials and imaging conditions. Progress towards scalable analysis has consequently been constrained by both the limited diversity of openly available annotated datasets and the absence of broadly applicable characterization tools. Here we developed UniEM as an integrated framework spanning real-data curation, controllable synthetic supervision and instance segmentation. UniEM establishes instance segmentation as a practical intermediate representation for converting heterogeneous electron micrographs into measurable objects. We evaluated this approach using a benchmark of 1,300 real micrographs, adaptation to previously unseen scenarios, reproduction of selected analyses from published studies and task-specific characterization of non-standard structures.

A central premise of UniEM is that synthetic and real data serve complementary roles. EMGen expands the training distribution across morphology, density, scale, texture, and imaging style, whereas fine-tuning on a smaller set of high-quality real images reduces the synthetic-to-real domain gap. The improvement observed with increasing model capacity suggests that stronger visual encoders can make more effective use of large-scale synthetic supervision. Moreover, combining filtered samples from complementary generators outperformed training with data from any single generator, indicating that instance-level EM analysis performance depends not only on visual fidelity but also on the breadth and complementarity of the training distribution. By jointly generating images, instance maps, and flow maps, EMGen also reduces the structural misalignment that can compromise conventional mask-to-image supervision. Thus, the value of synthetic EM data lies in the structural consistency and distributional coverage of the generated image--label pairs, rather than visual realism alone.

UniEM further supports annotation-free and synthetic-data-assisted fine-tuning when pixel-level annotations are unavailable for a new scenario. EMGen-assisted adaptation reduced the need for real target annotations by constructing synthetic supervision from descriptions of the target images. Because these prompts were derived from unlabeled target images, however, this experiment represents annotation-free, image-informed adaptation rather than fully prompt-only zero-shot transfer. The EM-Special experiments further showed that EMSeg could be adapted with limited annotations to structures outside the principal particle-segmentation setting. Such adaptability may be valuable in industrial environments, where images can often be inspected locally but cannot be widely shared or annotated at scale because of confidentiality constraints.

For practical application, the value of a segmentation model ultimately depends on whether its predictions support reliable scientific measurements, rather than on average precision alone. In EM-Paper, UniEM reproduced selected segmentation-derived measurements reported in published EM studies, including particle size, shape, roundness, aspect ratio and morphology distributions, and generally recovered conclusions consistent with the original analyses. This evaluation more closely reflects the requirements of materials research, in which statistical distributions and microstructural differences are often the quantities of interest. The remaining discrepancies also reveal important limits of literature-based analysis: published figures commonly have lower resolution than the original data, graphical elements can occlude objects, processing procedures are incompletely reported, and definitions of instances, boundaries and statistical thresholds vary among studies.

Several limitations define the present scope of UniEM. The framework was evaluated primarily on SEM and TEM images, with substantial representation from battery materials, metals and alloys. Its applicability to atomic-resolution imaging, electron diffraction, three-dimensional tomography and other microscopy modalities therefore remains to be established. Synthetic data may also inherit biases from the curated real dataset, the pretrained generative backbone and the models used for textual annotation. Furthermore, filtering synthetic samples with EMSeg introduces potential model dependence and confirmation bias. Future implementations should incorporate independent segmentation models, expert auditing, geometric-consistency measures or model ensembles to evaluate synthetic labels. More generally, visual and distributional similarity alone cannot establish the physical validity of generated microstructures, which will require task-specific scientific validation.

The longer-term opportunity is to connect automated microscopy with quantitative and high-throughput materials research. Extending UniEM from static two-dimensional images to in situ sequences, three-dimensional tomography and cross-magnification analysis would broaden the types of structural evolution that can be measured. Integrating uncertainty estimation, anomaly detection and expert review could prevent segmentation errors from propagating into scientific conclusions. Coupling these capabilities to automated experimental platforms may ultimately support real-time analysis of particle size, defect density and morphological evolution, as well as feedback to synthesis and processing. By converting heterogeneous electron micrographs into structured, measurable instances, UniEM provides a scalable generalist model for more reproducible and scalable materials characterization.

\section{Methods}
\subsection{Dataset construction and annotation}\label{sec:method-data}

The dataset construction and annotation procedures largely follow those established in our previous work~\cite{wang2025em3m}, including data sources, image curation, and expert-assisted annotation. Here, we extend the dataset in scale and diversity while retaining the established workflow. Further details of the original data collection and analysis are provided in EM3M~\cite{wang2025em3m}.

\noindent
  \textbf{Image curation and artifact removal.} \quad
  All raw images were processed using a unified curation pipeline. Perceptual-hash-based deduplication and visual-similarity inspection were first applied to remove duplicate and near-
  duplicate samples. Images with insufficient resolution, severe blur, excessive compression, or visible corruption were then excluded. We also removed images dominated by non-microstructural
  content.
  Scale bars, embedded text, watermarks, instrument metadata, borders and annotation overlays can be memorized by generative models and reproduced as spurious structures. We therefore used a
  pretrained detection model to identify these elements and removed the corresponding samples or image regions before EMGen training. An additional sanitation step screened the resulting
  images for residual textual and graphical artifacts. This procedure produced a visually clean collection for subsequent image–text–mask annotation and multimodal generation.

  \bigskip \noindent
  \textbf{Text annotation.} \quad
  Each curated image was assigned structured textual descriptions using a semi-automated annotation pipeline based on Gemini 3.1 pro~\cite{google2026gemini31proapi} and GPT 5.5~\cite{openai2026gpt55}. The two models independently described each image at
  multiple levels of granularity. The annotation schema covered material category, microscopy modality, color configuration, morphology, density, spatial distribution, depth-wise layering,
  surface texture, boundary appearance and diameter distribution.
  For each image, we retained both sentence-level descriptions and compact phrase- or keyword-level descriptions, producing at least four candidate annotations. The detailed prompt input for LLM and the manual spot-checking process are provided in the Appendix~\ref{sec:app-prompt}.
  During EMGen training, these descriptions were randomly sampled and could be dropped or augmented to improve robustness to incomplete or recombined attribute conditions.

  \bigskip \noindent
  \textbf{Instance-mask annotation.} \quad
  Instance masks were produced through an iterative human-in-the-loop workflow. Domain experts first annotated a high-quality seed set, which was used with generative data augmentation to
  train an initial segmentation model. This model generated pseudo-masks for the remaining images. Professional annotators corrected these predictions, after which the masks underwent peer
  review and final validation by a materials-science expert.
  The validated masks were converted into two structured representations for segmentation and generation: a flow map and an instance map. Both representations were stored as three-channel RGB
  images.

  \textbf{Flow-map} \quad is generated by instance-label mask $I\in\mathbb{Z}^{H\times W}$, where $I(x,y)=0$ indicates background and each positive integer identifies a distinct instance. Following the Cellpose
  formulation~\cite{pachitariu2025cellpose}, an instance-wise vector field was computed within each foreground object. The first two channels store the encoded horizontal and vertical flow components, and the third
  channel stores the binary foreground mask:
  \begin{equation}
  \mathbf{F}(x,y)
  =
  \left[
  \mathcal{Q}\!\left(u(x,y)\right),
  \mathcal{Q}\!\left(v(x,y)\right),
  255\,M(x,y)
  \right],
  \end{equation}
  where $u(x,y)$ and $v(x,y)$ are the horizontal and vertical flow components, $\mathcal{Q}(\cdot)$ maps signed flow values to the 8-bit image range, and
  \begin{equation}
  M(x,y)=I(x,y)>0.
  \end{equation}
  Thus, background and foreground pixels in the third channel take values of 0 and 255, respectively.

  \textbf{Instance map} combines distance map, boundary mask, and boundary map. Specifically, the green channel stores the binary foreground mask:
  \begin{equation}
  C_G(x,y)=255\,M(x,y).
  \end{equation}
  The red channel stores the normalized Euclidean distance transform map:
  \begin{equation}
  C_R(x,y)
  =
  255\,
  \operatorname{clip}
  \left(
  \frac{\operatorname{EDT}\!\left(M_{\mathrm{s}}\right)(x,y)}
  {d_{\max}},
  0,
  1
  \right),
  \end{equation}
  where $\operatorname{EDT}(\cdot)$ denotes the Euclidean distance transform and $d_{\max}$ is the clipping threshold. 
The blue channel stores the boundary map, which are calculated separately for each object to avoid artifacts caused by directly applying morphological operations to integer-valued labels. The boundary metric is
  defined as
  \begin{equation}
  B(x,y)
  =
  \mathbb{1}
  \left[
  \sum_{k=1}^{N}
  \left(
  \delta_{k}(M_k)(x,y)
  -
  \epsilon_{k}(M_k)(x,y)
  \right)
  >0
  \right],
  \end{equation}
  where $\delta_{k}(\cdot)$ and $\epsilon_{k}(\cdot)$ denote morphological dilation and erosion using structuring element $k$. The blue channel is
  \begin{equation}
  C_B(x,y)=255\,B(x,y).
  \end{equation}
  To prevent touching objects from forming a connected region during distance transformation, boundary pixels are removed from the foreground mask:
  \begin{equation}
  M_{\mathrm{s}}(x,y)
  =
  M(x,y)\left[1-B(x,y)\right].
  \end{equation}
  The final three-channel representation is
  \begin{equation}
  \mathbf{C}(x,y)
  =
  \left[
  C_R(x,y),
  C_G(x,y),
  C_B(x,y)
  \right].
  \end{equation}
  Accordingly, the RGB channels encode the normalized distance transform, binary foreground mask and instance boundary, respectively.




\subsection{Benchmark construction and evaluation}

  \noindent
  \textbf{EM-Common.} \quad
We organized the curated real-image dataset into a hierarchical benchmark for evaluating instance segmentation in electron micrographs. The benchmark EM-Common
  contains 1,300 images, including 600 releasable images (46.2\%) and 700 restricted-access images (53.8\%). All images were annotated with instance-level masks and structured image attributes following
  the same annotation and quality-control protocol. The releasable subset comprises 240 images (40.0\%) from established open-access EM datasets and 360 images (60.0\%) mined from more than 10,000 materials-science publications. The literature-derived images underwent deduplication, quality filtering, artifact removal, and expert validation before annotation. Separation
  between the training and test sets was manually verified. The selected samples in the test set were challenging, distributionally representative samples with low annotation ambiguity.
  The releasable subset supports reproducible comparison using accessible data, whereas the restricted-access subset evaluates model performance on microstructures acquired under industrially relevant
  conditions.
  
  \bigskip \noindent
  \textbf{EM-Novel.} \quad
  We constructed EM-Novel to assess UniEM on novel unseen scenarios that were absent from the training sets of both EMSeg and EMGen. The benchmark contains three scenarios: restricted-access cross-sectional lithium iron phosphate micrographs ($n=30$), stained cells
  from the Cellpose dataset~\cite{stringer2021cellpose} ($n=20$), and a bacterial dataset ~\cite{pubdt_bacteria} from Kaggle ($n=30$). Dataset exclusion was performed at the scenario level to prevent overlap with model training data.

  For each scenario, we first evaluated the pretrained EMSeg model directly on the real test images. This result was treated as the baseline. We then provided EMGen with structured
  textual descriptions of the target scenario and generated image--mask--flow triplets with related morphology and imaging appearance. These synthetic samples were used to fine-tune EMSeg
  without introducing annotated real images from the target scenario. The adapted model was subsequently evaluated on the same held-out real test set. Performance before and after synthetic-
  data-assisted adaptation was compared using $\operatorname{AP}_{50}$, $\operatorname{AP}_{70}$ and $\operatorname{AP}_{90}$.

  To distinguish baseline from EMGen-assisted adaptation, we generated 5,556 synthetic training samples for the three scenarios and used them to fine-tune EMSeg for 30,000 optimization steps. Fine-
  tuning used an initial learning rate of $5\times10^{-5}$ with a cosine learning-rate schedule, and the random seed was fixed at 42 for reproducibility. Prompts for synthetic-data generation
  were reconstructed by processing the unlabeled target images in batches with GPT-5.5 and Gemini 3.1 Pro, which independently generated descriptive prompts from the image content. No separate
  validation subset was constructed; the real images in EM-Novel were retained for evaluating the adapted model on the target scenarios.

  \bigskip \noindent
  \textbf{EM-Paper.} \quad
  We constructed EM-Paper to evaluate whether UniEM could reproduce quantitative analyses reported in published materials-science studies. The benchmark contains 20 papers, 601 representative electron micrographs obtained from the published paper. The selected studies in EM-Paper report microstructural measurements that can be derived from segmentation masks, including particle
  size, aspect ratio, roundness, circularity, convexity, shape category and other morphology statistics.


  This benchmark has compiled statistics on 147 metrics from 20 papers, including 133 morphological analysis metrics such as circularity, particle size, convexity, etc. 8 subjective conclusion metrics derived by researchers, such as histograms and trend plots, and 6 metrics calculated with ground truth, such as Intersection over Union (IoU).

  For each scalar reference value $y_i$ and reproduced value $\hat{y}_i$, relative error was calculated as

  \begin{equation}
  e_i
  =
  \frac{|\hat{y}_i-y_i|}
  {\max(|y_i|,\varepsilon)},
  \end{equation}

  where $\varepsilon$ is a small constant used to avoid division by zero. A reproduced result was considered numerically consistent when $
  e_i < 0.25.$
  The overall numerical agreement rate was calculated as
  \begin{equation}
  R_{\mathrm{agree}}
  =
  \frac{1}{N}
  \sum_{i=1}^{N}
  \mathbb{1}(e_i<0.25),
  \end{equation}
  where $N$ is the number of evaluated scalar measurements. For distribution plots, we assessed whether the reproduced analysis preserved the principal distributional pattern and the
  scientific conclusion reported in the source study.

  In total, EM-Paper contains 601 evaluated images and 147 non-overlapping analysis metrics, of which 119 metrics were reproduced within the 25\% relative-error threshold. More details are provided in Appendix to support independent verification.

  \bigskip \noindent
  \textbf{EM-Special.} \quad
  We constructed EM-Special to evaluate whether UniEM could be adapted to microstructural objects that differ from the particle-like instances represented in the principal benchmark.
  The benchmark contains two application-specific tasks: measurement of whisker-tip thickness (135 in training set and 38 in test set) and segmentation of surface cracks on spherical particles (169 in training set and 25 in test set). For each task, images were manually annotated and divided into training and test sets.

  EMSeg was fine-tuned independently for each task using only its corresponding training set. Segmentation accuracy was evaluated on the held-out test set using mask IoU. For a test set
  containing $N$ annotated instances, mean IoU was calculated as:
  \begin{equation}
  \operatorname{mIoU}
  =
  \frac{1}{N}
  \sum_{i=1}^{N}
  \operatorname{IoU}(P_i,G_i),
  \end{equation}
  where $P_i$ and $G_i$ denote the matched predicted and ground-truth masks for instance $i$. We additionally compared the distributions of task-specific measurements derived from predicted
  and manually annotated masks. These measurements included crack counts and areas for spherical particles and width distributions for particle or whisker tips. 

\subsection{EMSeg}

  \noindent
  \textbf{Model architecture.} \quad
  EMSeg retains the flow-field representation and dynamics-based instance reconstruction of Cellpose, while replacing its U-Net-style convolutional encoder--decoder with a DINOv3 Vision
  Transformer (ViT). The Transformer encoder models long-range spatial relationships between microstructural objects and their surrounding context, which is particularly useful for electron
  micrographs containing dense, touching or morphologically heterogeneous instances. EMSeg supports the ViT-S, ViT-B, ViT-L and ViT-H variants of DINOv3. Unless otherwise specified, we used
  ViT-B, which represents each image patch as a 768-dimensional token.
  The pretrained $16\times16$ patch-projection kernel was retained, with its stride set to either $P=16$ or $P=8$. A stride of 16 produces non-overlapping patches and provides greater
  computational efficiency, whereas a stride of 8 introduces overlap between adjacent patches and preserves denser spatial information for resolving small objects and weak boundaries, albeit
  with a substantially larger number of Transformer tokens.
  The output patch tokens were rearranged into a two-dimensional feature map and projected to pixel-level predictions through a lightweight $1\times1$ convolution followed by pixel
  rearrangement. The three output channels represent the horizontal flow component, vertical flow component and foreground logit, respectively. This output representation is consistent with
  Cellpose and therefore permits the use of its flow-based supervision and instance-reconstruction procedure.

  \bigskip \noindent
  \textbf{Ignore-mask handling.} \quad
  Dense electron micrographs frequently contain regions in which reliable instance annotation is not possible, for example because of severe overlap, ambiguous boundaries, imaging artifacts
  or truncated structures. We represented these uncertain regions using a binary ignore mask, where ignored pixels were excluded throughout target construction and optimization. Notably, we also calculate the ignore mask of synthetic EM image (Sec.\ref{sec:method-EMGen}).
  Before generating the flow targets, ignored regions were removed from the instance annotations so that ambiguous structures did not produce artificial instance centres or unreliable flow
  vectors. The ignore mask underwent the same cropping, padding and geometric transformations as the input image and instance labels, thereby maintaining pixel-wise alignment throughout
  training. Neither the foreground classification loss nor the flow-regression loss was evaluated at ignored pixels.

  \bigskip \noindent
  \textbf{Supervision and loss function.} \quad
  EMSeg uses the flow-field targets and binary foreground masks defined by Cellpose. The flow branch was trained using mean-squared error, with target flow vectors scaled by a factor of five
  following the original Cellpose formulation. The foreground branch was optimized using binary cross-entropy with logits.
  $M_{i,p}=0$ denote the set of valid pixels, where $M_{i,p}=1$ indicates that pixel $p$ belongs to the ignore mask. The masked training objective was defined as
  \begin{equation}
  \mathcal{L}_{\mathrm{total}}
  =
  \frac{1}{|\Omega|}
  \sum_{p\in\Omega}
  (1-M_{i,p})
  \left[
  \frac{\lambda_{\mathrm{flow}}}{2}
  m_p
  \left\|
  \hat{\mathbf d}_p-5\mathbf d_p
  \right\|_2^2
  +
  \lambda_{\mathrm{prob}}
  \operatorname{BCEWithLogits}(\hat s_p,m_p)
  \right]
  ,
  \end{equation}
  where $\hat{\mathbf{d}}_{p}=(\hat{d}_{y,p},\hat{d}_{x,p})$ and $\mathbf{d}_{p}$ are the predicted and target flow vectors at pixel $p$, respectively; $\hat{s}_{p}$ is the predicted
  foreground logit, $m_{p}$ is the binary foreground label, and $M_i$ is the ignore mask.
  By default, we set $\lambda_{\mathrm{flow}}=0.5,
  \lambda_{\mathrm{prob}}=1.0$.
  This masked objective prevents uncertain annotations from contributing to either component of the training loss.

  \bigskip \noindent
  \textbf{Image normalization and spatial augmentation.} \quad
  Each input image was normalized using its first and 99th intensity percentiles to reduce variation arising from differences in microscope settings, detector response, exposure and extreme
  pixel values. Images smaller than the target training resolution were centre-padded, whereas larger images were randomly cropped online. Identical spatial transformations were applied to
  the input image, instance labels and ignore mask.
  Directly cropping a precomputed Cellpose flow field can produce inconsistent supervision when an instance is truncated and its original centre lies outside the cropped region. We therefore
  applied the spatial transformation to the instance labels first and regenerated the flow targets from the visible instances within each crop. This procedure ensures that the target flow
  directions remain consistent with the object regions visible to the model.

  \bigskip \noindent
  \textbf{Staged model training.} \quad
  We adopted a two-stage training strategy to balance large-scale optimization efficiency with high-resolution boundary localization. During pretraining, EMSeg was trained on approximately
  200,000 images presented at a resolution of $512\times512$ pixels. The reduced resolution limited the number of Transformer tokens and lowered the memory and computational requirements of
  large-scale training. The model was trained for 500,000 iterations with a batch size of 32 using AdamW, an initial learning rate of $2\times10^{-4}$ and cosine learning-rate decay.
  The pretrained model was subsequently fine-tuned on approximately 10,000 high-quality, instance-annotated images at a resolution of $1024\times1024$ pixels. The increased resolution
  retained finer boundary information and improved the representation of small and densely distributed objects. To avoid disrupting the representations acquired during pretraining, the
  initial learning rate was reduced to $5\times10^{-5}$ and the model was optimized for a further 30,000 iterations.
  Stochastic depth was applied to the Transformer encoder during training, with the drop probability increasing linearly from the shallowest to the deepest block and reaching a maximum of
  0.4. Stochastic depth was disabled during validation and inference.

  \bigskip \noindent
  \textbf{Inference and instance reconstruction.} \quad
  During inference, EMSeg predicts a two-dimensional flow field and a foreground probability map for each input image. Foreground pixels are propagated along the predicted flow field using
  Cellpose dynamics, and pixels converging to the same endpoint are grouped into individual instances. The reconstructed masks are subsequently refined using the standard Cellpose post-
  processing procedure. Under the evaluation configuration used in this study, EMSeg processed each image in approximately 2--3\,s while retaining high-resolution pixel-level predictions.


\subsection{EMGen}\label{sec:method-EMGen}

  \noindent
  \textbf{Model architecture and training strategy.} \quad
  EMGen is a three-branch generative framework designed to produce aligned EM images, flow maps and instance maps. The image branch was initialized from the pretrained Z-Image Transformer,
  whereas each map branch was initialized using the first ten Transformer blocks of Z-Image. The model was trained on approximately 10,000 paired EM image--mask--caption samples using three
  consecutive stages. We first fine-tuned the complete Z-Image model via LoRA. We then fully fine-tuned the ten initialized Transformer blocks in the two map branches. Finally, the three
  branches were jointly fine-tuned using LoRA to align their generative distributions.

  EMGen was trained for a total of 500,000 iterations using Adam with a constant learning rate of $1\times10^{-4}$ and a batch size of 4. The default LoRA rank was 128 for all three branches.
  During training and inference, the feed-forward layers in the attention blocks were adapted using the proposed LoRA mixture-of-experts module. The image-to-text attention weights in the
  multimodal diffusion Transformer (mmDiT) were shared across the three branches to maintain consistent semantic conditioning.

  \noindent
  \textbf{Conditional multi-modality normalization (CMN)} \quad synchronizes the intermediate representations of the three generation branches during denoising. Let $\mathbf{x}$ denote the feature of the
  current branch, $\mathbf{c}$ the feature received from another modality and $t$ the denoising time step. CMN applies time-dependent affine modulation as

  \begin{equation}
  \begin{aligned}
  \boldsymbol{\alpha}=\operatorname{Linear}(t),\quad
  \boldsymbol{\beta}&=\operatorname{MLP}_{1}(\mathbf{c}),\quad
  \boldsymbol{\gamma}=\operatorname{MLP}_{2}(\mathbf{c}), \\
    \mathbf{x}_{\mathrm{out}}
  &=
  \mathbf{x}
  +
  \boldsymbol{\alpha}\odot
  \left(
  \boldsymbol{\gamma}\odot\mathbf{x}
  +
  \boldsymbol{\beta}
  \right),
  \end{aligned}
  \end{equation}
  where $\operatorname{Linear}(\cdot)$ and $\operatorname{MLP}(\cdot)$ are learnable transformations and $\odot$ denotes element-wise multiplication. CMN modules were inserted into the first
  ten Transformer blocks to facilitate information exchange among the image, flow-map and instance-map branches.

  \bigskip \noindent
  \textbf{LoRA Mixture of Experts.} \quad
  To improve the compositional modelling of EM attributes, we incorporated $N$ parallel LoRA experts into the output projection of each multimodal attention block, while retaining standard
  LoRA modules elsewhere. A router $R(\cdot)$ selects experts according to the visual tokens $\mathbf{x}$ and the attribute-level text embeddings $\{\mathbf{p}_{a,0},\ldots,\mathbf{p}_{a,M-
  1}\}$. The routing scores were averaged over the retained text attributes:

  \begin{equation}
  \hat{\mathbf{r}}
  =
  \frac{1}{M}
  \sum_{j=0}^{M-1}
  R(\mathbf{x},\mathbf{p}_{a,j}).
  \end{equation}
  Because text attributes were randomly dropped during training, $M$ varied between samples. Based on $\hat{\mathbf{r}}$, the router retained the $k$ highest-scoring experts and normalized
  their weights using softmax. The resulting output was

  \begin{equation}
  \mathbf{x}_{\mathrm{out}}
  =
  \operatorname{Base}(\mathbf{x})
  +
  \frac{\alpha_{\mathrm{L}}}{r}
  \sum_{i=1}^{N}
  g_i
  \mathbf{W}_{i}^{B}\mathbf{W}_{i}^{A}\mathbf{x},
  \qquad
  \mathbf{g}
  =
  \operatorname{softmax}
  \left(
  \operatorname{TopK}(\hat{\mathbf{r}},k)
  \right),
  \end{equation}
  where $\operatorname{Base}(\cdot)$ denotes the original linear projection, $\mathbf{W}_{i}^{A}$ and $\mathbf{W}_{i}^{B}$ are the low-rank parameters of expert $i$, and $\alpha_{\mathrm{L}}$
  is the LoRA scaling factor. We used $N=8$ experts, selected $k=2$ experts for each input, and set the expert rank and scaling factor to $r=32$ and $\alpha_{\mathrm{L}}=32$, respectively.

  To prevent the router from repeatedly selecting a small subset of experts, we introduced an expert-load-balancing loss:
  \begin{equation}
  \mathcal{L}_{\mathrm{balance}}
  =
  N\sum_{i=1}^{N}p_i q_i,
  \end{equation}
  where $q_i$ is the proportion of tokens assigned to expert $i$ and $p_i=mean(R(\mathbf{x},\mathbf{p}_{a,j}))$ is its mean routing probability. We further introduced an attribute-routing diversity loss to encourage distinct
  attributes to activate different experts:
  \begin{equation}
  \mathcal{L}_{\mathrm{diversity}}
  =
  \frac{1}{M(M-1)}
  \sum_{i\neq j}
  \operatorname{cos}
  \left[
  R(\mathbf{x},\mathbf{p}_{a,i}),
  R(\mathbf{x},\mathbf{p}_{a,j})
  \right].
  \end{equation}

  \noindent
  \textbf{Training objective and implementation.} \quad
  EMGen was trained using a rectified-flow objective. For each generation branch $b$, a noisy latent was constructed as
  $\mathbf{z}_{t}^{(b)}=(1-t)\mathbf{z}_{0}^{(b)}+t\boldsymbol{\epsilon}^{(b)}$, where $\mathbf{z}_{0}^{(b)}$ is the clean latent and $\boldsymbol{\epsilon}^{(b)}$ is Gaussian noise. The
  rectified-flow loss was
  \begin{equation}
  \mathcal{L}_{\mathrm{rf}}
  =
  \mathbb{E}
  \left[
  \sum_{b\in\{\mathrm{img},\mathrm{flow},\mathrm{ins}\}}
  \left\|
  v_{\theta}^{(b)}
  \left(
  \mathbf{z}_{t}^{(b)},t,\mathbf{c}
  \right)
  -
  \left(
  \boldsymbol{\epsilon}^{(b)}-\mathbf{z}_{0}^{(b)}
  \right)
  \right\|_{2}^{2}
  \right],
  \end{equation}
 where, $v_{\theta}^{(b)}$ predicts the velocity field of branch $b$ conditioned on the caption $\mathbf{c}$, and $\boldsymbol{\epsilon}^{(b)}-\mathbf{z}_{0}^{(b)}$ is the target velocity
  along the linear rectified-flow path.
  Thus, the complete training objective was
  \begin{equation}
  \mathcal{L}
  =
  \mathcal{L}_{\mathrm{rf}}
  +
  \lambda_b\mathcal{L}_{\mathrm{balance}}
  +
  \lambda_d\mathcal{L}_{\mathrm{diversity}},
  \end{equation}
  where $\lambda_b=0.01$ and $\lambda_d=0.001$. Random flipping and rotation were applied during training. EMGen and the ControlNet and FLUXControl baselines were trained and evaluated using
  the same curated dataset. All experiments were conducted on two NVIDIA A100 GPUs with 80\,GB of memory. EMGen was implemented in Python 3.10 and PyTorch 2.1.

  \bigskip \noindent
  \textbf{Synthetic-data generation.} \quad
  During inference, captions were sampled from the training dataset and combined with independently sampled Gaussian noise to generate aligned image--mask pairs. Considering that the generated instance maps cannot be directly converted into instance labels due to color deviation, the pretrained EMSeg model
  was then applied to each generated instance map to recover discrete instance masks. These masks were converted to the Labelme JSON format and used as ground-truth annotations for downstream
  segmentation training. Because the generated instance maps contain explicit boundary and spatial information, flow-based reconstruction was sufficient to obtain high-quality instance
  annotations.

  \bigskip \noindent
  \textbf{Inference for unseen novel scenarios.} \quad
  To adapt EMSeg to previously unseen microstructural scenarios, we first generated structured descriptions for the available target images. EMGen then used these descriptions to synthesize
  corresponding image--mask pairs. The generated instance maps were processed by the pretrained EMSeg model, and the resulting pseudo-labels were used to fine-tune EMSeg for the target
  scenario. 

  \bigskip \noindent
  \textbf{Mask-to-image baselines.} \quad
  We used ControlNet and FLUXControl as mask-to-image baselines. Because these methods require an input mask, we additionally fine-tuned a text-to-image model using LoRA to generate flow
  maps. The pretrained EMSeg model was subsequently applied to the generated flow maps, and the resulting masks were converted into instance maps for conditioning the baseline models.
  Preliminary comparisons indicated that directly generating instance maps with a single text-to-image model produced more geometric distortions and structural artifacts than generating flow
  maps, probably because the single-branch model lacked cross-modal constraints. During image synthesis, the generated instance maps and their associated captions were supplied to each mask-to-image model, and the conditioning masks were retained as annotations for EMSeg training.


  \bigskip \noindent
  \textbf{Synthetic-data filtering.} \quad
Synthetic samples from EMGen and the mask-to-image baselines were filtered based on style similarity and segmentation consistency. For style filtering, we extracted DINO features from real and synthetic images and computed the mean cosine similarity between each synthetic image and the real images within the corresponding scenario. The lowest-scoring 15\% of synthetic samples in each scenario were discarded. For structural filtering, segmentation consistency was measured as the fraction of the total particle area belonging to correctly matched instances ($\mathrm{IoU}>0.5$), by comparing the predictions of a pretrained EMSeg model on the synthetic image and its corresponding flow-map-derived labels (generated from EMGen or the input conditions for mask-to-image baselines). Samples with a segmentation consistency score below 0.25 were discarded. For the remaining samples, we additionally retained an instance-level ignore mask, marking regions associated with mismatched instances ($\mathrm{IoU}<0.5$) to exclude unreliable supervision during subsequent EMSeg training. This two-level filtering strategy removes low-quality samples while preserving reliable regions within partially inconsistent images.

\backmatter

\bibliography{sn-bibliography}

@book{brandon2013microstructural,
  title={Microstructural Characterization of Materials},
  author={Brandon, David and Kaplan, Wayne D},
  year={2013},
  publisher={John Wiley \& Sons},
  address={Hoboken, NJ}
}

@book{callister2022fundamentals,
  title={Fundamentals of Materials Science and Engineering},
  author={Callister, William D and Rethwisch, David G},
  year={2022},
  publisher={John Wiley \& Sons},
  address={Hoboken, NJ}
}

@article{simeoni2025dinov3,
  title={Dinov3},
  author={Sim{\'e}oni, Oriane and Vo, Huy V and Seitzer, Maximilian and Baldassarre, Federico and Oquab, Maxime and Jose, Cijo and Khalidov, Vasil and Szafraniec, Marc and Yi, Seungeun and Ramamonjisoa, Micha{\"e}l and others},
  journal={arXiv preprint arXiv:2508.10104},
  year={2025}
}

@book{goldstein2017scanning,
  title={Scanning Electron Microscopy and X-ray Microanalysis},
  author={Goldstein, Joseph I and Newbury, Dale E and Michael, Joseph R and Ritchie, Nicholas WM and Scott, John Henry J and Joy, David C},
  year={2017},
  publisher={Springer},
  address={New York, NY}
}

@article{choudhary2022recent,
  title={Recent advances and applications of deep learning methods in materials science},
  author={Choudhary, Kamal and DeCost, Brian and Chen, Chi and Jain, Anubhav and Tavazza, Francesca and Cohn, Ryan and Park, Cheol Woo and Choudhary, Alok and Agrawal, Ankit and Billinge, Simon JL and others},
  journal={npj Computational Materials},
  volume={8},
  number={1},
  pages={59},
  year={2022},
  publisher={Nature Publishing Group UK London}
}

@article{stuckner2022microstructure,
  title={Microstructure segmentation with deep learning encoders pre-trained on a large microscopy dataset},
  author={Stuckner, Joshua and Harder, Bryan and Smith, Timothy M},
  journal={npj Computational Materials},
  volume={8},
  number={1},
  pages={200},
  year={2022},
  publisher={Nature Publishing Group UK London}
}

@article{ruhle2021workflow,
  title={Workflow towards automated segmentation of agglomerated, non-spherical particles from electron microscopy images using artificial neural networks},
  author={R{\"u}hle, Bastian and Krumrey, Julian Frederic and Hodoroaba, Vasile-Dan},
  journal={Scientific reports},
  volume={11},
  number={1},
  pages={4942},
  year={2021},
  publisher={Nature Publishing Group UK London}
}

@article{akers2021rapid,
  title={Rapid and flexible segmentation of electron microscopy data using few-shot machine learning},
  author={Akers, Sarah and Kautz, Elizabeth and Trevino-Gavito, Andrea and Olszta, Matthew and Matthews, Bethany E and Wang, Le and Du, Yingge and Spurgeon, Steven R},
  journal={npj Computational Materials},
  volume={7},
  number={1},
  pages={187},
  year={2021},
  publisher={Nature Publishing Group UK London}
}

@article{ju2021macro,
  title={A macro-nano-atomic--scale high-throughput approach for material research},
  author={Ju, Yiwei and Li, Shuai and Yuan, Xiaofei and Cui, Lei and Godfrey, Andy and Yan, Yunjie and Cheng, Zhiying and Zhong, Xiaoyan and Zhu, Jing},
  journal={Science Advances},
  volume={7},
  number={49},
  pages={eabj8804},
  year={2021},
  publisher={American Association for the Advancement of Science}
}

@article{horwath2020understanding,
  title={Understanding important features of deep learning models for segmentation of high-resolution transmission electron microscopy images},
  author={Horwath, James P and Zakharov, Dmitri N and M{\'e}gret, R{\'e}mi and Stach, Eric A},
  journal={npj Computational Materials},
  volume={6},
  number={1},
  pages={108},
  year={2020},
  publisher={Nature Publishing Group UK London}
}

@article{rettenberger2024uncertainty,
  title={Uncertainty-aware particle segmentation for electron microscopy at varied length scales},
  author={Rettenberger, Luca and Szymanski, Nathan J and Zeng, Yan and Schuetzke, Jan and Wang, Shilong and Ceder, Gerbrand and Reischl, Markus},
  journal={npj Computational Materials},
  volume={10},
  number={1},
  pages={124},
  year={2024},
  publisher={Nature Publishing Group UK London}
}

@article{okunev2020nanoparticle,
  title={Nanoparticle recognition on scanning probe microscopy images using computer vision and deep learning},
  author={Okunev, Alexey G and Mashukov, Mikhail Yu and Nartova, Anna V and Matveev, Andrey V},
  journal={Nanomaterials},
  volume={10},
  number={7},
  pages={1285},
  year={2020},
  publisher={MDPI}
}

@article{shi2022automatic,
  title={Automatic quantification and classification of microplastics in scanning electron micrographs via deep learning},
  author={Shi, Bin and Patel, Medhavi and Yu, Dian and Yan, Jihui and Li, Zhengyu and Petriw, David and Pruyn, Thomas and Smyth, Kelsey and Passeport, Elodie and Miller, RJ Dwayne and others},
  journal={Science of The Total Environment},
  volume={825},
  pages={153903},
  year={2022},
  publisher={Elsevier}
}

@article{yildirim2021bayesian,
  title={Bayesian particle instance segmentation for electron microscopy image quantification},
  author={Yildirim, Batuhan and Cole, Jacqueline M},
  journal={Journal of Chemical Information and Modeling},
  volume={61},
  number={3},
  pages={1136--1149},
  year={2021},
  publisher={ACS Publications}
}

@article{aversa2018first,
  title={The first annotated set of scanning electron microscopy images for nanoscience},
  author={Aversa, Rossella and Modarres, Mohammad Hadi and Cozzini, Stefano and Ciancio, Regina and Chiusole, Alberto},
  journal={Scientific data},
  volume={5},
  number={1},
  pages={180172},
  year={2018},
  publisher={Nature Publishing Group}
}

@article{rettenberger2025leveraging,
  title={Leveraging unlabeled SEM datasets with self-supervised learning for enhanced particle segmentation},
  author={Rettenberger, Luca and Szymanski, Nathan J and Giunto, Andrea and Dartsi, Olympia and Jain, Anubhav and Ceder, Gerbrand and Hagenmeyer, Veit and Reischl, Markus},
  journal={npj Computational Materials},
  volume={11},
  number={1},
  pages={289},
  year={2025},
  publisher={Nature Publishing Group UK London}
}

@article{stringer2021cellpose,
  title={Cellpose: a generalist algorithm for cellular segmentation},
  author={Stringer, Carsen and Wang, Tim and Michaelos, Michalis and Pachitariu, Marius},
  journal={Nature methods},
  volume={18},
  number={1},
  pages={100--106},
  year={2021},
  publisher={Nature Publishing Group US New York}
}

@dataset{pubdt_bacteria,
  author    = {{praneethreddyphn}},
  title     = {{SEM Images}},
  publisher = {Kaggle},
  url       = {https://www.kaggle.com/datasets/praneethreddyphn/sem-images},
  note      = {Bacterial SEM images on laser-treated tooth discs},
  urldate   = {2026-09-03}
}

@article{pachitariu2025cellpose,
  title={Cellpose-SAM: superhuman generalization for cellular segmentation},
  author={Pachitariu, Marius and Rariden, Michael and Stringer, Carsen},
  journal={BioRxiv},
  pages={2025--04},
  year={2025},
  publisher={Cold Spring Harbor Laboratory}
}

@article{archit2025segment,
  title={Segment anything for microscopy},
  author={Archit, Anwai and Freckmann, Luca and Nair, Sushmita and Khalid, Nabeel and Hilt, Paul and Rajashekar, Vikas and Freitag, Marei and Teuber, Carolin and Spitzner, Melanie and Tapia Contreras, Constanza and others},
  journal={Nature methods},
  volume={22},
  number={3},
  pages={579--591},
  year={2025},
  publisher={Nature Publishing Group US New York}
}

@article{marks2025cellsam,
  title={CellSAM: a foundation model for cell segmentation},
  author={Marks, Markus and Israel, Uriah and Dilip, Rohit and Li, Qilin and Yu, Changhua and Laubscher, Emily and Iqbal, Ahamed and Pradhan, Elora and Ates, Ada and Abt, Martin and others},
  journal={Nature Methods},
  pages={1--9},
  year={2025},
  publisher={Nature Publishing Group US New York}
}

@article{lin2022deep,
  title={A deep learned nanowire segmentation model using synthetic data augmentation},
  author={Lin, Binbin and Emami, Nima and Santos, David A and Luo, Yuting and Banerjee, Sarbajit and Xu, Bai-Xiang},
  journal={npj Computational Materials},
  volume={8},
  number={1},
  pages={88},
  year={2022},
  publisher={Nature Publishing Group UK London}
}

@article{kharin2020deep,
  title={Deep learning for scanning electron microscopy: Synthetic data for the nanoparticles detection},
  author={Kharin, A Yu},
  journal={Ultramicroscopy},
  volume={219},
  pages={113125},
  year={2020},
  publisher={Elsevier}
}

@article{rangel2024robust,
  title={A robust synthetic data generation framework for machine learning in high-resolution transmission electron microscopy (HRTEM)},
  author={Rangel DaCosta, Luis and Sytwu, Katherine and Groschner, Catherine K and Scott, Mary C},
  journal={npj Computational Materials},
  volume={10},
  number={1},
  pages={165},
  year={2024},
  publisher={Nature Publishing Group UK London}
}

@article{jamali2026thinking,
  title={Thinking microscopes: agentic AI and the future of electron microscopy},
  author={Jamali, Vida and Aghazadeh, Amirali and Kacher, Josh},
  journal={npj Computational Materials},
  volume={12},
  number={1},
  pages={149},
  year={2026},
  publisher={Nature Publishing Group UK London}
}

@article{kandel2023demonstration,
  title={Demonstration of an AI-driven workflow for autonomous high-resolution scanning microscopy},
  author={Kandel, Saugat and Zhou, Tao and Babu, Anakha V and Di, Zichao and Li, Xinxin and Ma, Xuedan and Holt, Martin and Miceli, Antonino and Phatak, Charudatta and Cherukara, Mathew J},
  journal={Nature Communications},
  volume={14},
  number={1},
  pages={5501},
  year={2023},
  publisher={Nature Publishing Group UK London}
}

@article{durmaz2021deep,
  title={A deep learning approach for complex microstructure inference},
  author={Durmaz, Ali Riza and M{\"u}ller, Martin and Lei, Bo and Thomas, Akhil and Britz, Dominik and Holm, Elizabeth A and Eberl, Chris and M{\"u}cklich, Frank and Gumbsch, Peter},
  journal={Nature communications},
  volume={12},
  number={1},
  pages={6272},
  year={2021},
  publisher={Nature Publishing Group UK London}
}

@article{kalinin2023machine,
  title={Machine learning for automated experimentation in scanning transmission electron microscopy},
  author={Kalinin, Sergei V and Mukherjee, Debangshu and Roccapriore, Kevin and Blaiszik, Benjamin J and Ghosh, Ayana and Ziatdinov, Maxim A and Al-Najjar, Anees and Doty, Christina and Akers, Sarah and Rao, Nageswara S and others},
  journal={npj Computational Materials},
  volume={9},
  number={1},
  pages={227},
  year={2023},
  publisher={Nature Publishing Group UK London}
}

@article{possart2025addressing,
  title={Addressing data scarcity in nanomaterial segmentation networks with differentiable rendering and generative modeling},
  author={Possart, Dennis and Mill, Leonid and Vollnhals, Florian and Hildebrand, Tor and Suter, Peter and Hoffmann, Mathis and Utz, Jonas and Augsburger, Daniel and Thies, Mareike and Gu, Mingxuan and others},
  journal={npj Computational Materials},
  volume={11},
  number={1},
  pages={197},
  year={2025},
  publisher={Nature Publishing Group UK London}
}

@inproceedings{wang2025em3m,
  title={EM3M: An Electron Micrograph Dataset for Microstructural Segmentation and Generation},
  author={Wang, Nan and Xia, Zhiyi and Li, Yiming and Zhang, Siyuan and Tang, Shi and Fan, Zoe and Fang, Xi and Tao, Haoyi and Ke, Guolin and Hong, Yanhui},
  booktitle={European Conference on Computer Vision},
  pages={576--594},
  year={2026},
  organization={Springer}
}

@article{shi2022u,
  title={U-RISC: an annotated ultra-high-resolution electron microscopy dataset challenging the existing deep learning algorithms},
  author={Shi, Ruohua and Wang, Wenyao and Li, Zhixuan and He, Liuyuan and Sheng, Kaiwen and Ma, Lei and Du, Kai and Jiang, Tingting and Huang, Tiejun},
  journal={Frontiers in Computational Neuroscience},
  volume={16},
  pages={842760},
  year={2022},
  publisher={Frontiers Media SA}
}

@article{ma2021data,
  title={Data privacy protection in microscopic image analysis for material data mining},
  author={Ma, Boyuan and Yin, Xiang and Ban, Xiaojuan and Huang, Haiyou and Zhang, Neng and Wang, Hao and Xue, Weihua},
  journal={arXiv preprint arXiv:2111.07892},
  year={2021}
}

@article{opatz2025sharing,
  title={Sharing Research Data in Collaborative Material Science and Engineering Projects},
  author={Opatz, Tim and Feldhoff, Kim and Wiemer, Hajo and Ihlenfeldt, Steffen},
  journal={Data},
  volume={10},
  number={4},
  pages={53},
  year={2025},
  publisher={MDPI}
}

@article{fid,
  title={Gans trained by a two time-scale update rule converge to a local nash equilibrium},
  author={Heusel, Martin and Ramsauer, Hubert and Unterthiner, Thomas and Nessler, Bernhard and Hochreiter, Sepp},
  journal={Advances in neural information processing systems},
  volume={30},
  year={2017}
}

@inproceedings{controlnet,
  title={Adding conditional control to text-to-image diffusion models},
  author={Zhang, Lvmin and Rao, Anyi and Agrawala, Maneesh},
  booktitle={2023 IEEE/CVF International Conference on Computer Vision (ICCV)},
  pages={3813--3824},
  year={2023},
  organization={IEEE}
}

@article{labs2025flux,
  title={Flux. 1 kontext: Flow matching for in-context image generation and editing in latent space},
  author={Labs, Black Forest and Batifol, Stephen and Blattmann, Andreas and Boesel, Frederic and Consul, Saksham and Diagne, Cyril and Dockhorn, Tim and English, Jack and English, Zion and Esser, Patrick and others},
  journal={arXiv preprint arXiv:2506.15742},
  year={2025}
}

@inproceedings{sd3,
  title={Scaling rectified flow transformers for high-resolution image synthesis},
  author={Esser, Patrick and Kulal, Sumith and Blattmann, Andreas and Entezari, Rahim and M{\"u}ller, Jonas and Saini, Harry and Levi, Yam and Lorenz, Dominik and Sauer, Axel and Boesel, Frederic and others},
  booktitle={Forty-first international conference on machine learning},
  year={2024}
}

@inproceedings{tide,
  title={A unified image-dense annotation generation model for underwater scenes},
  author={Lin, Hongkai and Liang, Dingkang and Qi, Zhenghao and Bai, Xiang},
  booktitle={2025 IEEE/CVF Conference on Computer Vision and Pattern Recognition (CVPR)},
  pages={961--970},
  year={2025},
  organization={IEEE}
}

@article{zimage,
  title={Z-image: An efficient image generation foundation model with single-stream diffusion transformer},
  author={Cai, Huanqia and Cao, Sihan and Du, Ruoyi and Gao, Peng and Hao, Aiming and Hoi, Steven and Hou, Zhaohui and Huang, Shijie and Jiang, Dengyang and Jiang, Yuming and others},
  journal={arXiv preprint arXiv:2511.22699},
  year={2025}
}

@article{zhang2026enabling,
  title={Enabling instructional image editing with in-context generation in large scale diffusion transformer},
  author={Zhang, Zechuan and Xie, Ji and Lu, Yu and Yang, Zongxin and Yang, Yi},
  journal={Advances in Neural Information Processing Systems},
  volume={38},
  pages={139195--139227},
  year={2026}
}

@article{hu2021lora,
  title={Lora: Low-rank adaptation of large language models},
  author={Hu, Edward J and Shen, Yelong and Wallis, Phillip and Allen-Zhu, Zeyuan and Li, Yuanzhi and Wang, Shean and Wang, Lu and Chen, Weizhu},
  journal={arXiv preprint arXiv:2106.09685},
  year={2021}
}

@inproceedings{ruiz2023dreambooth,
  title={Dreambooth: Fine tuning text-to-image diffusion models for subject-driven generation},
  author={Ruiz, Nataniel and Li, Yuanzhen and Jampani, Varun and Pritch, Yael and Rubinstein, Michael and Aberman, Kfir},
  booktitle={2023 IEEE/CVF Conference on Computer Vision and Pattern Recognition (CVPR)},
  pages={22500--22510},
  year={2023},
  organization={IEEE}
}

@article{tsne,
  title={Visualizing data using t-SNE.},
  author={Van der Maaten, Laurens and Hinton, Geoffrey},
  journal={Journal of machine learning research},
  volume={9},
  number={11},
  year={2008}
}

@inproceedings{he2017mask,
  title={Mask r-cnn},
  author={He, Kaiming and Gkioxari, Georgia and Doll{\'a}r, Piotr and Girshick, Ross},
  booktitle={Proceedings of the IEEE international conference on computer vision},
  pages={2961--2969},
  year={2017}
}

@article{cai2019cascade,
  title={Cascade R-CNN: High quality object detection and instance segmentation},
  author={Cai, Zhaowei and Vasconcelos, Nuno},
  journal={IEEE transactions on pattern analysis and machine intelligence},
  volume={43},
  number={5},
  pages={1483--1498},
  year={2019},
  publisher={IEEE}
}

@inproceedings{chen2019hybrid,
  title={Hybrid task cascade for instance segmentation},
  author={Chen, Kai and Pang, Jiangmiao and Wang, Jiaqi and Xiong, Yu and Li, Xiaoxiao and Sun, Shuyang and Feng, Wansen and Liu, Ziwei and Shi, Jianping and Ouyang, Wanli and others},
  booktitle={Proceedings of the IEEE/CVF conference on computer vision and pattern recognition},
  pages={4974--4983},
  year={2019}
}

@inproceedings{bolya2019yolact,
  title={Yolact: Real-time instance segmentation},
  author={Bolya, Daniel and Zhou, Chong and Xiao, Fanyi and Lee, Yong Jae},
  booktitle={Proceedings of the IEEE/CVF international conference on computer vision},
  pages={9157--9166},
  year={2019}
}

@misc{Jocher_Ultralytics_YOLO_2023,
author = {Jocher, Glenn and Qiu, Jing and Chaurasia, Ayush},
license = {AGPL-3.0},
month = jan,
title = {{Ultralytics YOLO}},
url = {https://github.com/ultralytics/ultralytics},
version = {8.0.0},
year = {2023}
}

@article{wang2020solov2,
  title={Solov2: Dynamic and fast instance segmentation},
  author={Wang, Xinlong and Zhang, Rufeng and Kong, Tao and Li, Lei and Shen, Chunhua},
  journal={Advances in Neural information processing systems},
  volume={33},
  pages={17721--17732},
  year={2020}
}

@inproceedings{he2023fastinst,
  title={Fastinst: A simple query-based model for real-time instance segmentation},
  author={He, Junjie and Li, Pengyu and Geng, Yifeng and Xie, Xuansong},
  booktitle={Proceedings of the IEEE/CVF conference on computer vision and pattern recognition},
  pages={23663--23672},
  year={2023}
}

@article{cheng2021mask2former,
  title={Masked-attention Mask Transformer for Universal Image Segmentation},
  author={Bowen Cheng and Ishan Misra and Alexander G. Schwing and Alexander Kirillov and Rohit Girdhar},
  journal={CVPR},
  year={2022}
}

@inproceedings{li2023maskdino,
  title={Mask dino: Towards a unified transformer-based framework for object detection and segmentation},
  author={Li, Feng and Zhang, Hao and Xu, Huaizhe and Liu, Shilong and Zhang, Lei and Ni, Lionel M and Shum, Heung-Yeung},
  booktitle={Proceedings of the IEEE/CVF conference on computer vision and pattern recognition},
  pages={3041--3050},
  year={2023}
}

@inproceedings{schmidt2018,
  author    = {Uwe Schmidt and Martin Weigert and Coleman Broaddus and Gene Myers},
  title     = {Cell Detection with Star-Convex Polygons},
  booktitle = {Medical Image Computing and Computer Assisted Intervention - {MICCAI} 
  2018 - 21st International Conference, Granada, Spain, September 16-20, 2018, Proceedings, Part {II}},
  pages     = {265--273},
  year      = {2018},
  doi       = {10.1007/978-3-030-00934-2_30}
}

@article{chen2023cpp,
  title={CPP-net: Context-aware polygon proposal network for nucleus segmentation},
  author={Chen, Shengcong and Ding, Changxing and Liu, Minfeng and Cheng, Jun and Tao, Dacheng},
  journal={IEEE Transactions on Image Processing},
  volume={32},
  pages={980--994},
  year={2023},
  publisher={IEEE}
}

@article{graham2019hover,
  title={Hover-net: Simultaneous segmentation and classification of nuclei in multi-tissue histology images},
  author={Graham, Simon and Vu, Quoc Dang and Raza, Shan E Ahmed and Azam, Ayesha and Tsang, Yee Wah and Kwak, Jin Tae and Rajpoot, Nasir},
  journal={Medical image analysis},
  volume={58},
  pages={101563},
  year={2019},
  publisher={Elsevier}
}

@misc{openai2026gpt55,
  author       = {{OpenAI}},
  title        = {{GPT-5.5 Model Documentation}},
  year         = {2026},
  howpublished = {OpenAI API Documentation},
  url          = {https://developers.openai.com/api/docs/models/gpt-5.5},
  note         = {Accessed: 2026-09-16}
}

@misc{google2026gemini31proapi,
  author       = {{Google}},
  title        = {{Gemini 3.1 Pro Preview}},
  year         = {2026},
  howpublished = {Gemini API Documentation},
  url          = {https://ai.google.dev/gemini-api/docs/models/gemini-3.1-pro-preview},
  note         = {Accessed: 2026-09-16}
}

@article{horst2024cellvit,
  title={Cellvit: Vision transformers for precise cell segmentation and classification},
  author={H{\"o}rst, Fabian and Rempe, Moritz and Heine, Lukas and Seibold, Constantin and Keyl, Julius and Baldini, Giulia and Ugurel, Selma and Siveke, Jens and Gr{\"u}nwald, Barbara and Egger, Jan and others},
  journal={Medical Image Analysis},
  volume={94},
  pages={103143},
  year={2024},
  publisher={Elsevier}
}

@article{paper1,
  title={Size-resolved shape evolution in inorganic nanocrystals captured via high-throughput deep learning-driven statistical characterization},
  author={Cho, Min Gee and Sytwu, Katherine and Rangel DaCosta, Luis and Groschner, Catherine and Oh, Myoung Hwan and Scott, Mary C},
  journal={ACS nano},
  volume={18},
  number={43},
  pages={29736--29747},
  year={2024},
  publisher={ACS Publications}
}

@article{paper2,
  title={Pre-trained artificial intelligence-aided analysis of nanoparticles using the segment anything model},
  author={Monteiro, Gabriel AA and Monteiro, Bruno AA and Dos Santos, Jefersson A and Wittemann, Alexander},
  journal={Scientific Reports},
  volume={15},
  number={1},
  pages={2341},
  year={2025},
  publisher={Nature Publishing Group UK London}
}

@article{paper3,
  title={DualSight: multi-stage instance segmentation framework for improved precision},
  author={Price, Stephen and Judd, Kiran and Tsaknopoulos, Kyle and Neamtu, Rodica and Cote, Danielle L},
  journal={Scientific Reports},
  volume={15},
  number={1},
  pages={27521},
  year={2025},
  publisher={Nature Publishing Group UK London}
}

@article{paper4,
  title={DetectNano: deep learning detection in TEM images for high-throughput nanostructure characterization},
  author={Ferji, Khalid},
  journal={Nanoscale},
  volume={17},
  number={32},
  pages={18777--18786},
  year={2025},
  publisher={The Royal Society of Chemistry}
}

@article{paper5,
  title={Deep learning for three-dimensional segmentation of electron microscopy images of complex ceramic materials},
  author={Hirabayashi, Yu and Iga, Haruka and Ogawa, Hiroki and Tokuta, Shinnosuke and Shimada, Yusuke and Yamamoto, Akiyasu},
  journal={NPJ Computational Materials},
  volume={10},
  number={1},
  pages={46},
  year={2024},
  publisher={Nature Publishing Group UK London}
}

@article{paper6,
  title={Deep learning models for colloidal nanocrystal synthesis},
  author={Gu, Kai and Liang, Yingping and Su, Jiaming and Sun, Peihan and Peng, Jia and Miao, Naihua and Sun, Zhimei and Fu, Ying and Zhong, Haizheng and Zhang, Jun},
  journal={ACS nano},
  volume={19},
  number={45},
  pages={39025},
  year={2025}
}

@article{paper7,
  title={Addressing data scarcity in nanomaterial segmentation networks with differentiable rendering and generative modeling},
  author={Possart, Dennis and Mill, Leonid and Vollnhals, Florian and Hildebrand, Tor and Suter, Peter and Hoffmann, Mathis and Utz, Jonas and Augsburger, Daniel and Thies, Mareike and Gu, Mingxuan and others},
  journal={npj Computational Materials},
  volume={11},
  number={1},
  pages={197},
  year={2025},
  publisher={Nature Publishing Group UK London}
}

@article{paper8,
  title={Data-driven microstructural optimization of Ag-Bi-I perovskite-inspired materials},
  author={Nandishwara, Kshithij Mysore and Cheng, Shuan and Liu, Pengjun and Zhu, Huimin and Guo, Xiaoyu and Massabuau, Fabien C-P and Hoye, Robert LZ and Sun, Shijing},
  journal={npj Computational Materials},
  volume={11},
  number={1},
  pages={210},
  year={2025},
  publisher={Nature Publishing Group UK London}
}

@article{paper9,
  title={Mechanochemical fabrication and properties of CL-20/RDX nano co/mixed crystals},
  author={Song, Xiaolan and Wang, Yi and Zhao, Shanshan and Li, Fengsheng},
  journal={RSC advances},
  volume={8},
  number={59},
  pages={34126--34135},
  year={2018},
  publisher={The Royal Society of Chemistry}
}

@article{paper10,
  title={Preparation of core-shell-structured RDX@ PVDF microspheres with improved thermal stability and decreased mechanical sensitivity},
  author={Wu, Hulin and Jiang, Aifeng and Li, Mengru and Wang, Yanyan and Zhao, Fangchao and Li, Yanchun},
  journal={Polymers},
  volume={14},
  number={20},
  pages={4262},
  year={2022},
  publisher={MDPI}
}

@article{paper11,
  title={Porosity Quantification of additive Manufactured ti6al4v and cocrW alloys Produced by l-Pbf},
  author={Bidulsk{\`y}, Robert and Petrou{\v{s}}ek, Patrik and Bidulsk{\'a}, Jana and Hud{\'a}k, Radovan and {\v{Z}}iv{\v{c}}{\'a}k, Jozef and Actis Grande, Marco},
  journal={Archives of Metallurgy and Materials},
  pages={83--89},
  year={2022},
  publisher={Institute of Metallurgy and Materials Science of Polish Academy of Sciences}
}

@article{paper12,
  title={Comparison between virgin and recycled 316l ss and alsi10mg powders used for laser powder bed fusion additive manufacturing},
  author={Mohd Yusuf, Shahir and Choo, Edmund and Gao, Nong},
  journal={Metals},
  volume={10},
  number={12},
  pages={1625},
  year={2020},
  publisher={MDPI}
}

@article{paper13,
  title={Impact of surface and pore characteristics on fatigue life of laser powder bed fusion Ti--6Al--4V alloy described by neural network models},
  author={Moon, Seunghyun and Ma, Ruimin and Attardo, Ross and Tomonto, Charles and Nordin, Mark and Wheelock, Paul and Glavicic, Michael and Layman, Maxwell and Billo, Richard and Luo, Tengfei},
  journal={Scientific reports},
  volume={11},
  number={1},
  pages={20424},
  year={2021},
  publisher={Nature Publishing Group UK London}
}

@article{paper14,
  title={Nanosilica-toughened epoxy resins},
  author={Sprenger, Stephan},
  journal={Polymers},
  volume={12},
  number={8},
  pages={1777},
  year={2020},
  publisher={MDPI}
}

@article{paper15,
  title={Scanning electron microscopy datasets for local fibre volume fraction determination in non-crimp glass-fibre reinforced composites},
  author={Mikkelsen, Lars P and F{\ae}ster, S{\o}ren and Goutianos, Stergios and S{\o}rensen, Bent F},
  journal={Data in brief},
  volume={35},
  pages={106868},
  year={2021},
  publisher={Elsevier}
}

@article{paper16,
  title={Effect of core--shell rubber nanoparticles on the mechanical properties of epoxy and epoxy-based CFRP},
  author={Glaskova-Kuzmina, Tatjana and Stankevics, Leons and Tarasovs, Sergejs and Sevcenko, Jevgenijs and {\v{S}}pa{\v{c}}ek, Vladimir and Sarakovskis, Anatolijs and Zolotarjovs, Aleksejs and Shmits, Krishjanis and Aniskevich, Andrey},
  journal={Materials},
  volume={15},
  number={21},
  pages={7502},
  year={2022},
  publisher={MDPI}
}

@article{paper17,
  title={Optimization of the critical parameters of the spherical agglomeration crystallization method by the application of the quality by design approach},
  author={Gyulai, Orsolya and Kov{\'a}cs, Anita and Sov{\'a}ny, Tam{\'a}s and Cs{\'o}ka, Ildik{\'o} and Aigner, Zolt{\'a}n},
  journal={Materials},
  volume={11},
  number={4},
  pages={635},
  year={2018},
  publisher={MDPI}
}

@article{paper18,
  title={Organic solution advanced spray-dried microparticulate/nanoparticulate dry powders of lactomorphin for respiratory delivery: physicochemical characterization, in vitro aerosol dispersion, and cellular studies},
  author={Alabsi, Wafaa and Al-Obeidi, Fahad A and Polt, Robin and Mansour, Heidi M},
  journal={Pharmaceutics},
  volume={13},
  number={1},
  pages={26},
  year={2020},
  publisher={MDPI}
}

@article{paper19,
  title={Prediction of mefenamic acid crystal shape by random forest classification},
  author={Nakapraves, Siya and Warzecha, Monika and Mustoe, Chantal L and Srirambhatla, Vijay and Florence, Alastair J},
  journal={Pharmaceutical Research},
  volume={39},
  number={12},
  pages={3099--3111},
  year={2022},
  publisher={Springer}
}

@article{paper20,
  title={Tailoring crystal size distributions for product performance, compaction of paracetamol},
  author={Keshavarz, Leila and Pishnamazi, Mahboubeh and Khandavilli, UB Rao and Shirazian, Saeed and Collins, Maurice N and Walker, Gavin M and Frawley, Patrick J},
  journal={Arabian Journal of Chemistry},
  volume={14},
  number={4},
  pages={103089},
  year={2021},
  publisher={Elsevier}
}

\newpage

\bmhead{Supplementary information}
The Supplementary Information contains additional details on dataset composition, annotation protocols, extended segmentation evaluations, synthetic generation examples, and per-study results for the EM-Paper benchmark.

\section*{Declarations}


\begin{itemize}
\item Funding. No relevant funding.
\item Conflict of interest. All authors are employees of DP Technology. The authors declare no other competing interests.
\item Data availability. The datasets used in this study comprise curated real electron micrographs, instance-level annotations, structured textual descriptions, and synthetic image--label pairs generated by EMGen. The publicly distributable portion of EMDataset, including the releasable subset of EM-Common and associated annotations, is available at https://huggingface.co/datasets/UniParser/UniEM. The synthetic training data and evaluation metadata are also available, subject to applicable redistribution permissions. Certain experimentally acquired and industrial micrographs are subject to confidentiality or third-party licensing restrictions and cannot be publicly redistributed. Access to restricted datasets is subject to the permissions of the respective data owners.
\item Code availability. The implementation of UniEM, including EMGen and EMSeg, together with the data-processing, synthetic-data filtering, model training, inference, and benchmark evaluation pipelines, is publicly available at https://github.com/dptech-corp/UniEM. The repository includes configuration files and instructions for reproducing the reported experiments, subject to applicable third-party software and model licensing requirements.
\item Author contribution. Y.L. and N.W. jointly conceived the study. Y.L. developed the methodology, conducted the experiments and wrote the original draft of the manuscript. N.W. led the project, supervised the research and contributed to manuscript writing and revision. Z. X. contributed to data curation. S.Z., J.C. and H.W. contributed to data curation and experiments. C.F. and G.K. contributed to validation and manuscript revision. Y.H. supervised the research. All authors reviewed and approved the final manuscript.
\end{itemize}







\begin{appendices}

\section{Model Selection, Dataset Structure and Extended Evaluations}\label{secA1}
\subsection{Motivation and comparison of segmentation paradigms}

Instance segmentation methods evaluated in the earlier EM3M study~\cite{wang2025em3m} were grouped into three broad paradigms: detection-based, query-based and bottom-up methods. Detection-based approaches first identify object candidates and then predict an instance mask for each candidate. Two-stage methods, such as Mask R-CNN and related architectures, provide an intuitive separation between localization and mask prediction, but their performance can deteriorate when objects are densely packed or strongly overlap. One-stage detectors reduce the computational cost by predicting object locations and masks in a single pass, although this simplification can reduce mask quality for irregular or weakly bounded structures.

\begin{table}[t]
\caption{Baseline performance comparison of various instance segmentation methods on the sparse subset and the full dataset\cite{wang2025em3m}.}
\centering
\scriptsize
\setlength{\tabcolsep}{2.75pt}
\renewcommand{\arraystretch}{1.05}
\begin{tabular}{llcccccc}
\toprule
\multirow{2}{*}{Class} & 
\multirow{2}{*}{Method} & 
\multirow{2}{*}{\centering Backbone} & 
\multirow{2}{*}{\centering Params} &
\multicolumn{2}{c}{Sparse} & 
\multicolumn{2}{c}{All} \\
& & & & 
$mAP_{50}$ & $PQ_{50}$ & 
$mAP_{50}$ & $PQ_{50}$ \\
\midrule

\multirow{6}{*}{\makecell{Detection\\based}}     
& Mask R-CNN~\cite{he2017mask}           
& ResNeXt101 & 101M & 62.0 & 61.0 & - & - \\

& Cascade R-CNN~\cite{cai2019cascade}    
& ResNeXt101 & 135M & 62.4 & 62.2 & - & - \\

& HTC~\cite{chen2019hybrid}              
& ResNeXt101 & 137M & 49.7 & 53.8 & - & - \\ 

& YOLACT~\cite{bolya2019yolact}         
& ResNeXt101 & 93M & 53.8 & 53.7 & - & - \\

& YOLO11-seg~\cite{Jocher_Ultralytics_YOLO_2023} 
& ResNeXt101 & 116M & 61.9 & 60.5 & - & - \\

& SOLOv2~\cite{wang2020solov2} 
& ResNeXt101 & 113M & 33.9 & 45.4 & - & - \\

\midrule

\multirow{3}{*}{\makecell{Query\\based}}
& FastInst~\cite{he2023fastinst} 
& ResNeXt101 & 93M & 33.2 & 46.6 & - & - \\

& Mask2Former~\cite{cheng2021mask2former} 
& Swin-Base & 107M & 29.6 & 30.1 & - & - \\

& MaskDINO~\cite{li2023maskdino} 
& Swin-Base & 115M & 39.5 & 51.5 & - & - \\

\midrule

\multirow{6}{*}{\makecell{Flow\\based}} 
& Stardist~\cite{schmidt2018}           
& ViT-Base & 93M & 67.0 & 55.9 & 66.8 & 58.2 \\

& CPP-Net~\cite{chen2023cpp}        
& ViT-Base & 96M & 66.3 & 60.2 & 64.7 & 52.8 \\

& HoverNet~\cite{graham2019hover} 
& ViT-Base & 104M & 62.0 & 54.9 & 59.4 & 55.4 \\

& CellViT~\cite{horst2024cellvit}    
& ViT-Base & 131M & 60.8 & 62.5 & 67.2 & 60.0 \\

& Cellpose~\cite{pachitariu2025cellpose}    
& ViT-Base & 93M & 65.0 & 69.2 & 71.1 & 69.1 \\

& UniAIMS~\cite{wang2025em3m}        
& ViT-Base & 93M 
& \textbf{81.8} & \textbf{76.9} 
& \textbf{80.0} & \textbf{70.4} \\

\bottomrule
\end{tabular}
\label{tab:em3m_baseline}
\end{table}

Query-based methods formulate instance segmentation as set prediction. A fixed collection of learned queries is matched to the annotated instances during training, typically through bipartite assignment. This formulation is effective when the number of objects is moderate, but becomes difficult to optimize when a micrograph contains hundreds or thousands of instances. The fixed query budget can also limit the number of objects that can be represented in a single image.

Bottom-up methods instead predict a pixel-level representation from which individual objects are reconstructed. Depending on the method, this representation may consist of geometric distances, polygons, embeddings or vector fields. It avoids assigning a separate proposal or query to every object and is therefore better suited to highly crowded images. In the comparison, the flow-based Cellpose formulation provided the most stable balance between instance recovery and mask fidelity among the evaluated baselines. The corresponding results are summarized in Table~\ref{tab:em3m_baseline}.

The advantage of the flow representation is particularly relevant to materials EM. Each foreground pixel contributes to a vector field that points towards an object centre, and the predicted field is subsequently integrated to recover individual instances. This representation does not impose a fixed number of object queries and does not require a proposal for every particle. It can therefore remain computationally tractable as instance density increases. The comparison also identified an important limitation: pixel grouping and flow integration may accumulate local errors, especially for very large, weakly contrasted or heavily occluded structures. These observations motivated our use of the Cellpose flow formulation as the starting point for EMSeg, while leaving room for further improvements in flow prediction and post-processing.

\subsection{Prompt Design and Image-level Annotation}\label{sec:app-prompt}

To provide text conditioning at different levels of detail, we used Gemini 3.1 Pro~\cite{google2026gemini31proapi} and GPT-5.5~\cite{openai2026gpt55} to describe the material, imaging modality and microstructural appearance of each curated EM image. The models were instructed to report attributes such as material category, microscopy type, colour configuration, morphology, object density, spatial organization, layering, texture, boundary clarity and size distribution. Experts first defined the attribute vocabulary and supplied representative options for each attribute. These definitions were included in the instructions so that the two language models produced descriptions with a consistent scope and terminology rather than unconstrained free-form captions.

For each image, the models generated both a detailed description and a compact attribute-level description. We also used a cross-checking stage in which each model was asked to inspect the other model's output for missing attributes, contradictory statements and unsupported interpretations. Disagreements were flagged for manual review, and domain experts corrected the final annotations when necessary. The final dataset retained the accepted descriptions together with the image and instance-level mask.

\begin{tcolorbox}[
    title=Task for Electron Microscopy Annotation,
    colback=white,
    colframe=black!70,
    arc=5pt,
    fonttitle=\bfseries\ttfamily,
    breakable,
    enhanced,
    before skip=8pt,
    after skip=8pt
]
\scriptsize

You are an AI assistant preparing structured annotations for electron microscopy images.
Your task is to analyze the provided image and produce \textbf{THREE complementary text descriptions}:

\begin{enumerate}
    \item a natural-language caption for human readability;
    \item a compact multi-tag prompt with a fixed tag order;
    \item a structured prompt with explicit semantic fields.
\end{enumerate}

\vspace{0.8em}

Before writing the output, analyze the image at \textbf{THREE levels}:

\begin{itemize}
    \item \textbf{Global level}: overall layout, density, distribution, background, and contrast.
    \item \textbf{Instance level}: dominant object types, shapes, size variation, spatial relationships, and surface characteristics.
    \item \textbf{Boundary level}: edge sharpness, separability, contact, overlap, fusion, occlusion, or blurred boundaries.
\end{itemize}

\vspace{0.8em}

\textbf{IMPORTANT CONSTRAINTS:}

\begin{itemize}
    \item Describe only what is directly visible in the image.
    \item Do \textbf{NOT} infer material composition, chemical identity, biological identity, fabrication method, or processing history.
    \item Use neutral, technical descriptions suitable for scientific image annotation.
    \item If the imaging modality is not visually clear, use \texttt{"electron microscopy"} instead of guessing SEM or TEM.
    \item Do \textbf{NOT} include conflicting modalities such as both SEM and TEM unless both are explicitly provided as metadata.
    \item Keep all descriptions concise.
    \item Return \textbf{ONLY valid JSON}.
\end{itemize}

\vspace{1em}

Output the result in JSON format with exactly the following fields:

\begin{description}

    \item[\texttt{"detailed\_caption"}:]
    A concise natural-language caption.

    \begin{itemize}
        \item Describe the scene holistically, including dominant morphology, size variation, packing density, spatial distribution, instance relationships, and boundary clarity.
        \item Explicitly mention boundary clarity if instances are clearly separable, overlapping, fused, or blurred.
        \item Strictly under 55 words.
        \item Prefer standard acronyms such as SEM, TEM, and EBSD when the modality is known.
    \end{itemize}

    \item[\texttt{"tag\_prompt"}:]
    A comma-separated list of concise tags and short phrases.

    \begin{itemize}
        \item Strictly under 55 words.
        \item Use the following tag order exactly:
        \begin{enumerate}
            \item imaging style
            \item visual style
            \item subject type
            \item shape and morphology
            \item size distribution
            \item spatial layout and density
            \item surface texture
            \item boundary and separability cues
            \item image quality or artifacts
        \end{enumerate}
        \item Omit a category only if it is not visible or not applicable.
        \item Do not duplicate tags.
        \item Do not use full sentences.
    \end{itemize}

    \item[\texttt{"structural\_prompt"}:]
    A compact structured description using fixed semantic fields.

    \begin{itemize}
        \item Use the following field order exactly:
    \end{itemize}

    \item[\texttt{"imaging\_style"}:] ...; \\
    \item[\texttt{"visual\_style"}:] ...; \\
    \item[\texttt{"subject"}:] ...; \\
    \item[\texttt{"morphology"}:] ...; \\
    \item[\texttt{"size\_distribution"}:] ...; \\
    \item[\texttt{"spatial\_layout"}:] ...; \\
    \item[\texttt{"surface\_texture"}:] ...; \\
    \item[\texttt{"boundary\_cues"}:] ...; \\
    \item[\texttt{"image\_quality"}:] ...

    \begin{itemize}
        \item Use \texttt{"not visible"} for fields that cannot be determined from the image.
        \item Do not infer invisible information.
        \item Keep the field values short and technical.
    \end{itemize}

\end{description}

\vspace{1em}

Return \textbf{ONLY valid JSON} in the following format:

\vspace{0.5em}

\texttt{\{}
\begin{description}

    \item[\texttt{"detailed\_caption"}:]
    \texttt{"..."},

    \item[\texttt{"tag\_prompt"}:]
    \texttt{"..."},

    \item[\texttt{"structural\_prompt"}:]
    \texttt{"imaging\_style: ...; visual\_style: ...; subject: ...; morphology: ...; size\_distribution: ...; spatial\_layout: ...; surface\_texture: ...; boundary\_cues: ...; image\_quality: ..."}

\end{description}
\texttt{\}}

\end{tcolorbox}

\begin{tcolorbox}[
title=Task for Gemini\&GPT cross-check,
colback=white,
colframe=black!70,
arc=5pt,
fonttitle=\bfseries\ttfamily,
breakable,
pad at break=0pt,
bottomrule at break=0pt,
toprule at break=0pt
]
\scriptsize

You are an expert in electron microscopy image analysis.
Given an image and its generated annotation, evaluate whether the annotation is visually accurate and internally consistent.

\vspace{0.8em}

The annotation contains three outputs:
\begin{itemize}
    \item \textbf{detailed\_caption}: natural-language image description;
    \item \textbf{tag\_prompt}: compact visual tags;
    \item \textbf{structural\_prompt}: structured semantic description.
\end{itemize}

Please evaluate the following attributes:

\begin{itemize}
    \item \textbf{imaging\_style}: microscopy or imaging style;
    \item \textbf{visual\_style}: grayscale appearance, contrast, and background;
    \item \textbf{subject}: visible object or particle type;
    \item \textbf{morphology}: dominant shapes and morphology;
    \item \textbf{size\_distribution}: visible size variation;
    \item \textbf{spatial\_layout}: density, distribution, and spatial relationships;
    \item \textbf{surface\_texture}: visible surface characteristics;
    \item \textbf{boundary\_cues}: separability, contact, overlap, fusion, or blur;
    \item \textbf{image\_quality}: visible quality issues or artifacts;
    \item \textbf{cross\_format\_consistency}: consistency among the three annotation outputs.
\end{itemize}

\vspace{0.8em}

Judge only directly visible information. Do not infer material, chemical or biological identity, fabrication method, or processing history. If the modality is unclear, \texttt{"electron microscopy"} is acceptable. Minor wording differences are acceptable if the visual meaning is consistent.

\vspace{0.8em}

Return only valid JSON in the following format:

\texttt{\{}
\begin{description}

    \item[\texttt{"overall\_consistency"}:]
    \texttt{"Yes"} or \texttt{"No"},

    \item[\texttt{"attribute\_consistency"}:]
    \texttt{\{}
        \begin{description}
            \item[\texttt{"imaging\_style"}:] \texttt{"Yes"} or \texttt{"No"},
            \item[\texttt{"visual\_style"}:] \texttt{"Yes"} or \texttt{"No"},
            \item[\texttt{"subject"}:] \texttt{"Yes"} or \texttt{"No"},
            \item[\texttt{"morphology"}:] \texttt{"Yes"} or \texttt{"No"},
            \item[\texttt{"size\_distribution"}:] \texttt{"Yes"} or \texttt{"No"},
            \item[\texttt{"spatial\_layout"}:] \texttt{"Yes"} or \texttt{"No"},
            \item[\texttt{"surface\_texture"}:] \texttt{"Yes"} or \texttt{"No"},
            \item[\texttt{"boundary\_cues"}:] \texttt{"Yes"} or \texttt{"No"},
            \item[\texttt{"image\_quality"}:] \texttt{"Yes"} or \texttt{"No"},
            \item[\texttt{"cross\_format\_consistency"}:] \texttt{"Yes"} or \texttt{"No"}
        \end{description}
    \hspace{1.5em}\texttt{\}},

    \item[\texttt{"comments"}:]
    \texttt{\{}
        \begin{description}
            \item[\texttt{"attribute"}:] \texttt{"Brief explanation only if inconsistent"}
        \end{description}
    \hspace{1.5em}\texttt{\}}

\end{description}
\texttt{\}}

\end{tcolorbox}


\begin{table}[h]
\centering
\caption{Examples of image-level descriptions at different granularities.}
\label{tab:caption_examples}
\small
\renewcommand{\arraystretch}{1.15}

\begin{tabular}{p{0.96\linewidth}}
\toprule

\textbf{Attribute phrases} \\[2pt]

\textbf{GPT:}
electron microscopy, grayscale high-contrast, plate-like particle aggregates,
irregular rounded flakes with striations, moderately polydisperse, dense
clustered layout with dark gaps, grooved and pitted surfaces, mostly sharp
separable edges with partial overlap, mild blur and noise. \\[3pt]

\textbf{Gemini:}
SEM, grayscale, particle cross-sections, scalloped edges, circular shape,
linear striations, scattered pores, dark voids, sharp boundaries, high
contrast, out-of-focus background, distinct foreground instances. \\[2pt]

\midrule

\textbf{Detailed description} \\[2pt]

\textbf{GPT:}
Electron microscopy image showing large bright irregular plate-like
aggregates on a darker background. Objects vary moderately in size and are
densely arranged with dark gaps between them. Surfaces show parallel
striations and small pits. Boundaries are mostly distinct, with some cropped
edges and limited overlap or contact. \\[3pt]

\textbf{Gemini:}
SEM image of large, roughly circular particle cross-sections on a dark
background. The central instance displays a scalloped edge, linear surface
striations, and scattered dark pores. Boundaries are sharp and distinct,
clearly separating foreground particles from the out-of-focus background. \\

\bottomrule
\end{tabular}

\end{table}

\subsection{Visual Organization of the Real-image Dataset}

The curated real-image dataset contains 103 microstructural scenarios. Each scenario was named and defined by domain experts according to its material, morphology or intended application. Some scenarios retain the names of their source datasets, whereas others were named using their dominant structure and material, for example cross-linked fibrous tubes, spread three-dimensional grains, diamond particles, carbon nanotubes and graphite anodes. These expert-defined scenario labels are useful for data management and application-oriented evaluation, but they do not necessarily correspond to visually homogeneous classes. Images assigned to a single material or scenario can still vary substantially in morphology, density, contrast and imaging style.

To characterize the visual structure of the collection independently of the expert scenario labels, we extracted image features using a pretrained DINO encoder and applied $k$-means clustering, with $k=9$ determined by the best silhouette score. We then identified ``pure'' scenarios as those for which at least 80\% of the images were assigned to the same initial cluster. These scenarios were used to estimate cluster prototypes with greater visual coherence. Specifically, the cluster centroids were recomputed after reweighting the pure-scenario samples, and images from non-pure scenarios were reassigned according to their distance to the reweighted centroids. This procedure does not redefine the material labels. Instead, it provides a coarse visual organization that separates recurring appearance patterns across the broader collection.

The resulting nine clusters showed distinguishable trends in particle shape, color and density. Clusters 0, 2, 5, and 8 were approximately spherical particles, while there were obvious differences in size, density, and arrangement. Cluster 6 was dominated by block-like particles. Cluster 4 contained relatively sparse and heterogeneous objects. Clusters 3 and 7 were enriched for tubular or rod-like structures. Cluster 1 preferentially contained laterally spread or tiled particles. Because these visual properties can overlap within an image, the clusters should be interpreted as broad appearance groups rather than mutually exclusive material categories.

\subsection{Extended EMSeg Results across Visual Clusters}

\begin{figure}[t]
\centering
\includegraphics[width=\textwidth]{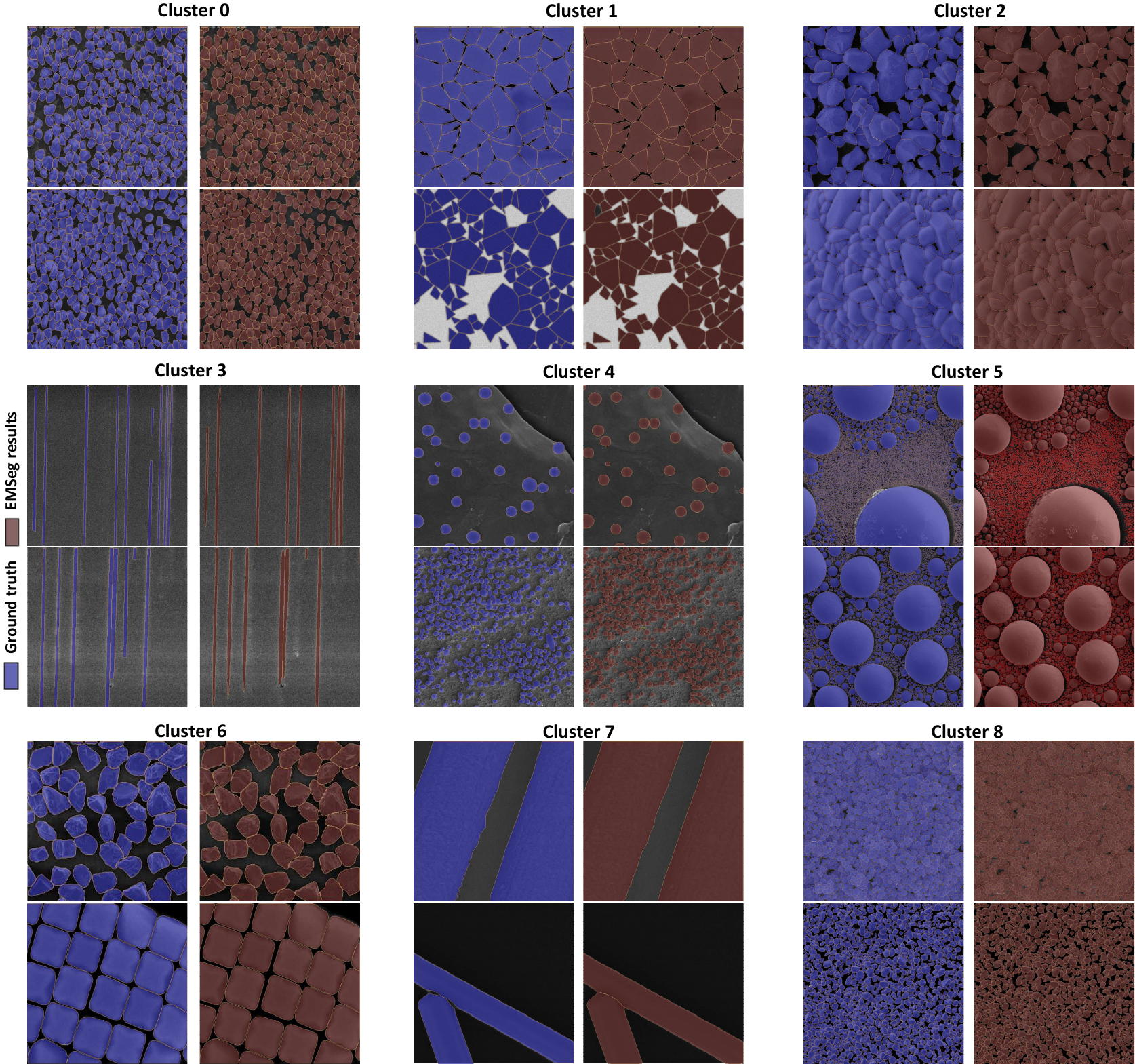}
\caption{Qualitative EMSeg results across the nine visual clusters, with representative test images, ground-truth masks, and predictions.}
\label{fig:appen-segres}
\end{figure}

We evaluated EMSeg qualitatively and quantitatively across the nine visual clusters to test whether its performance was restricted to a particular particle morphology or image style. Representative images, ground-truth masks and model predictions are shown in Fig.~\ref{fig:appen-segres}. The examples include dense particle assemblies, block-like objects, sparse heterogeneous structures, tubular or rod-like morphologies and laterally spread particles.

\begin{figure}[t]
\centering
\includegraphics[width=\textwidth]{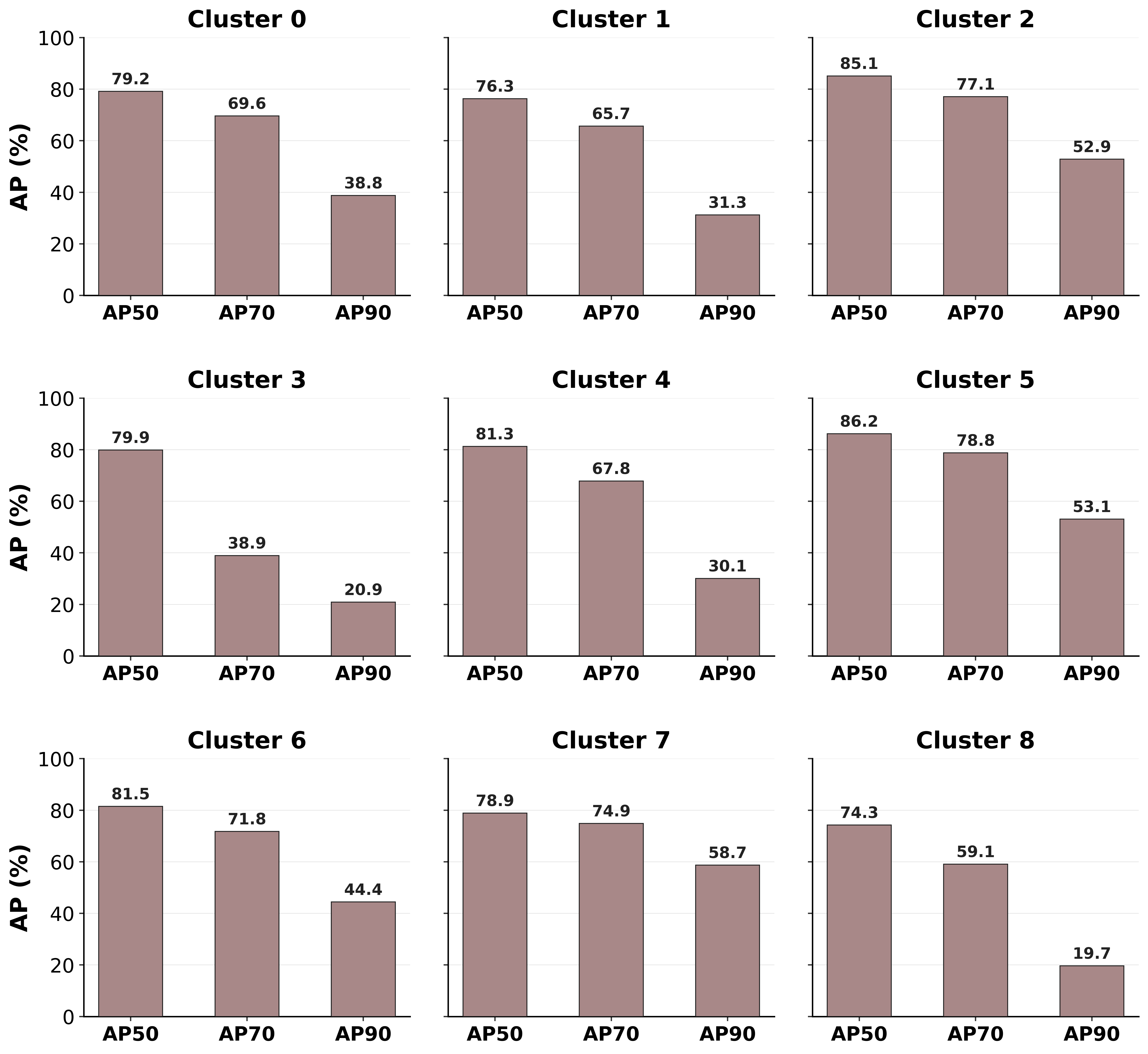}
\caption{Quantitative EMSeg results across the nine visual clusters, with the cluster-level segmentation metrics.}
\label{fig:appen-segres-ap}
\end{figure}

Across these groups, EMSeg recovered the major foreground structures and separated many touching instances despite changes in object density, boundary contrast, texture and scale. The flow representation was particularly useful in crowded regions, where object-level proposals or a fixed query budget can become limiting. The model also retained fine boundary information in scenes with irregular or weakly contrasted objects. Quantitative performance for each cluster are reported using the same metrics as the main benchmark, including $\mathrm{AP}_{50}$, $\mathrm{AP}_{70}$ and $\mathrm{AP}_{90}$, as shown in Fig.~\ref{fig:appen-segres-ap}.

\subsection{Additional Examples of Novel-scenario Generation}

To illustrate how EMGen can extend beyond the empirical distribution represented in its training data, we provide additional examples of both in-distribution and out-of-distribution generation. For in-distribution examples, the original caption and the corresponding real and generated images are shown without modifying the main attributes. For novel-scenario examples, selected attributes in the text prompt were changed, such as the material category, morphology, density, colour configuration or imaging modality. The resulting images and instance maps were then compared with the available target images at the level of global appearance and microstructural organization.

\begin{figure}[t]
\centering
\includegraphics[width=\linewidth]{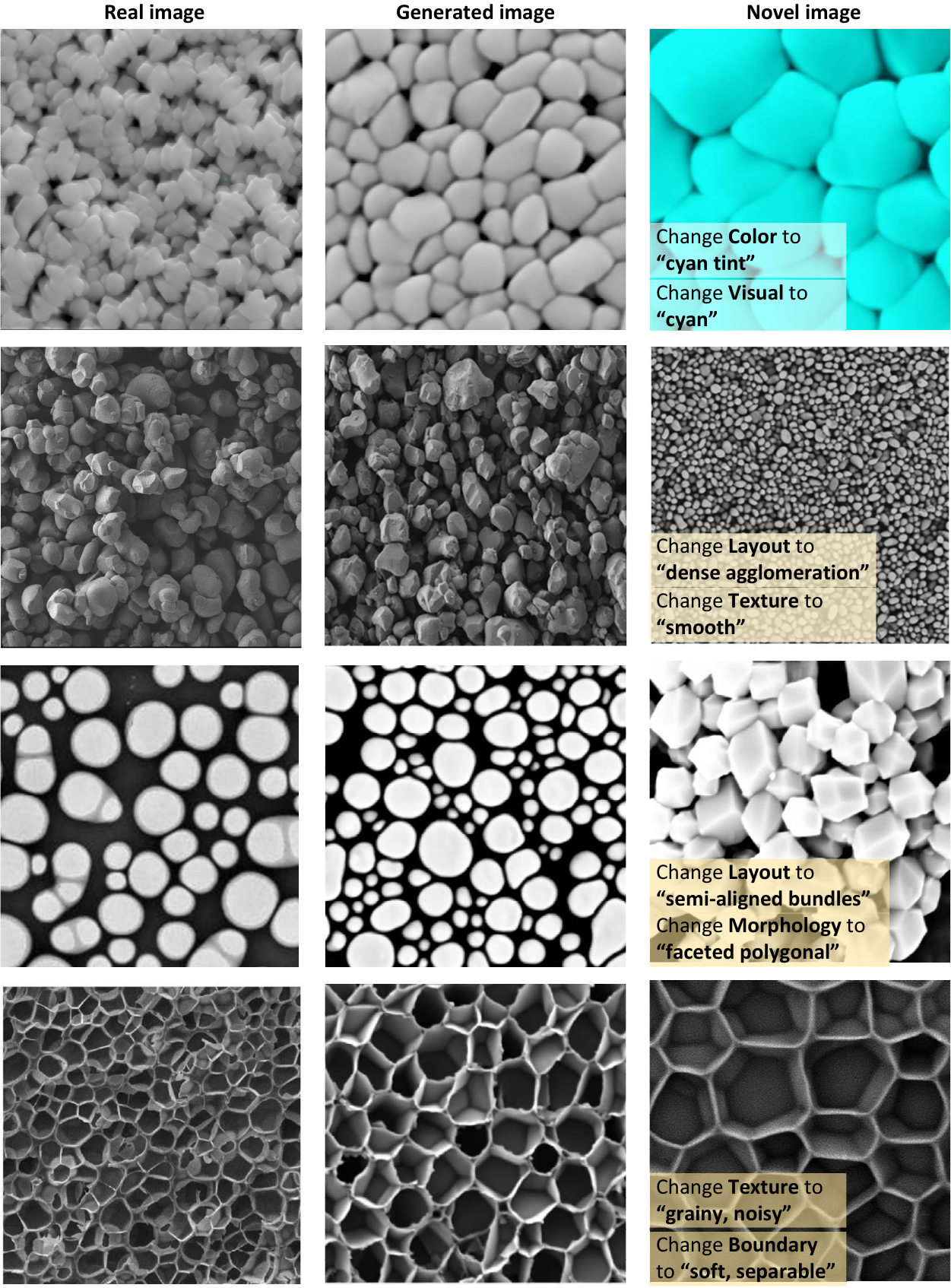}
\caption{Additional examples of EMGen generation in seen and novel distributions. Each row contain the real image, the reconstructed generated image and the novel image with target attributes.}
\label{fig:novel_generation_examples}
\end{figure}


\subsection{Additional Details of EM-Paper}
\label{sec:additional_em_paper}

\begin{figure}[!htp]
\centering
\includegraphics[width=\textwidth]{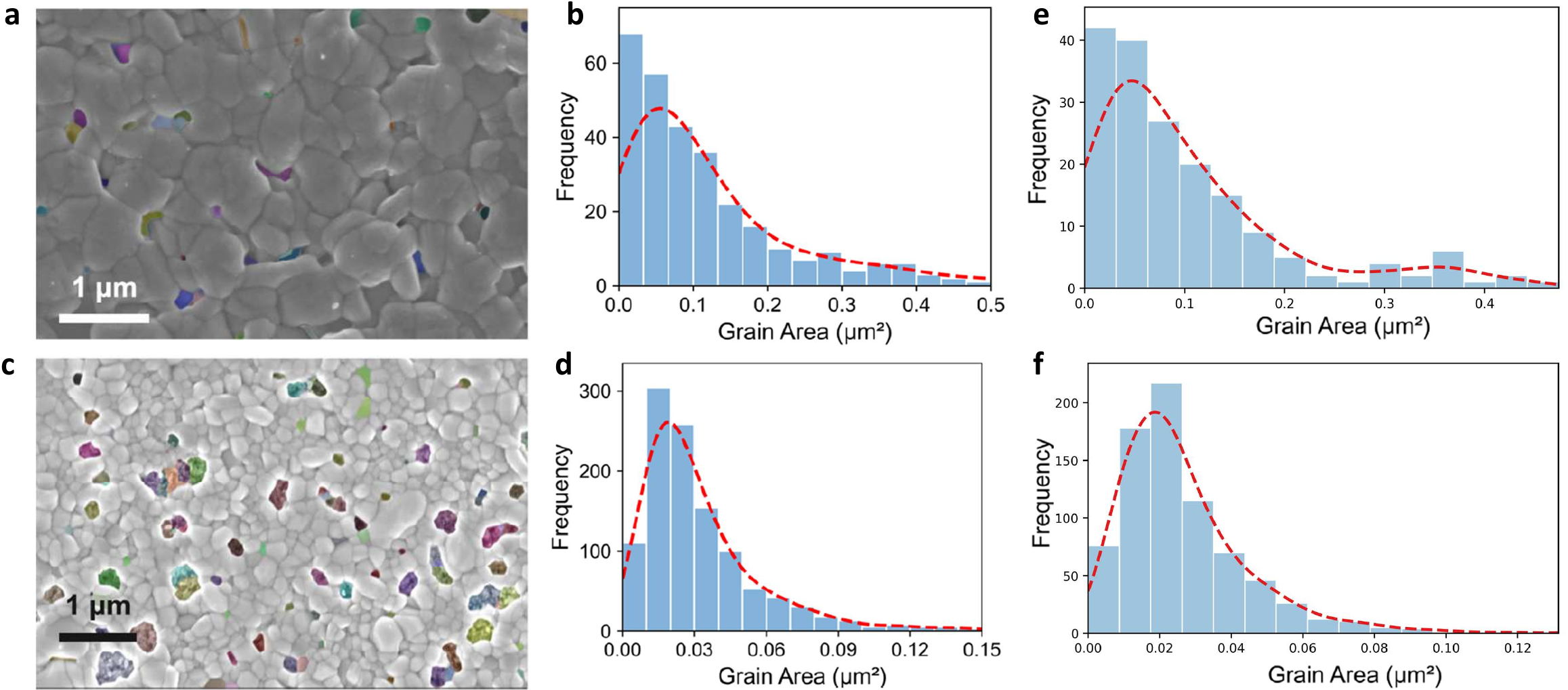}
\caption{
Validation of EMSeg for reproducing quantitative analyses from published EM study~\cite{paper8}.
\textbf{a,b,c,d} Representative EM images and reported analysis results from \textit{Fig. 2 of the original publication}. 
\textbf{e,f,} Corresponding quantitative analysis results generated by our framework.
}
\label{fig:paper3}
\end{figure}

\begin{figure}[!htp]
\centering
\includegraphics[width=\textwidth]{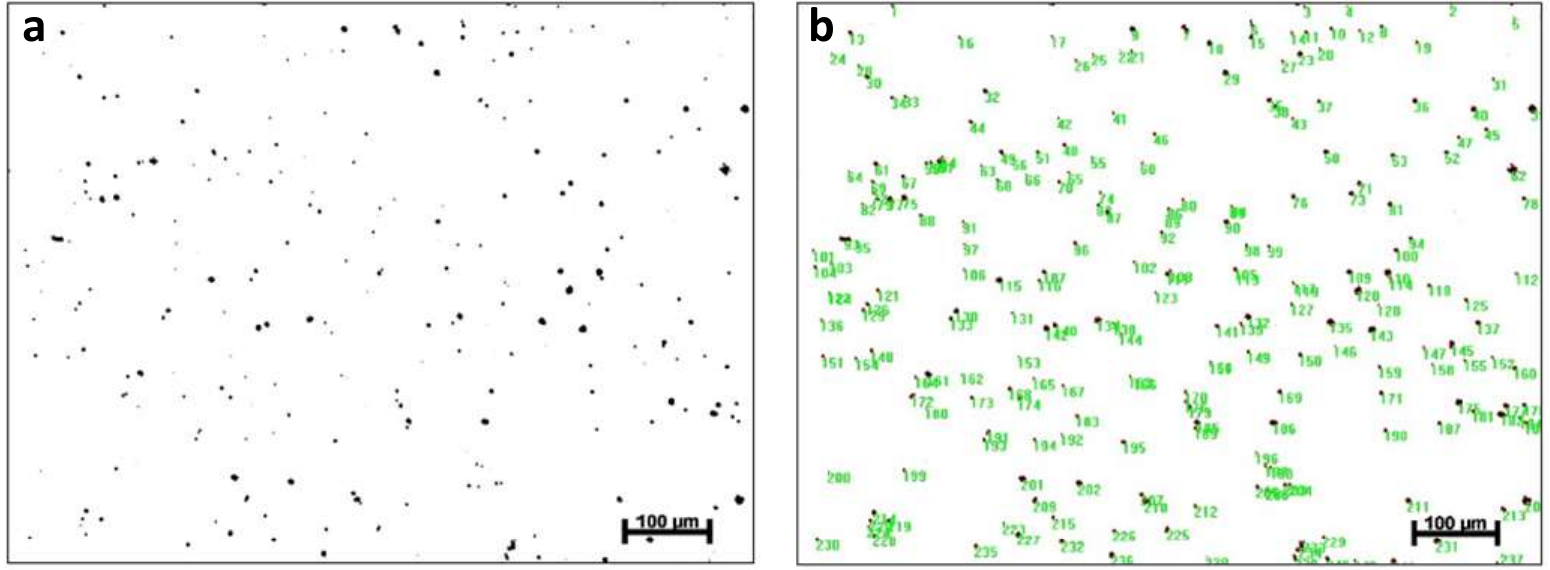}
\caption{
\textbf{a,b,} Representative EM images and evaluation results from \textit{Fig. 1 and Fig. 2 of the published EM study\cite{paper11}}.
}
\label{fig:paper4-img}
\end{figure}

\begin{figure}[!htp]
\centering
\includegraphics[width=\textwidth]{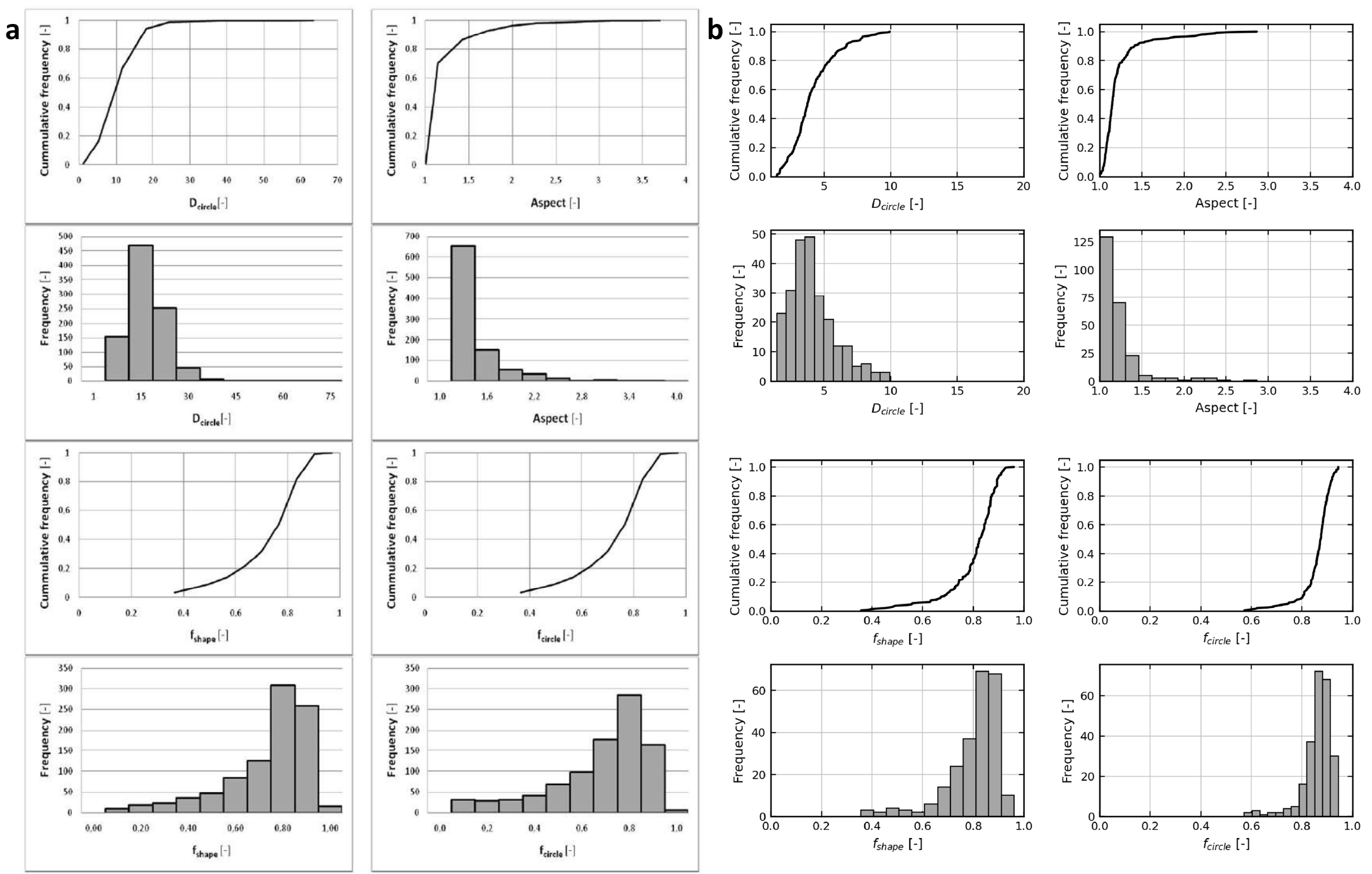}
\caption{
Validation of EMSeg for reproducing quantitative analyses from published EM studies\cite{paper11}.
\textbf{a,} Reported analysis results from \textit{Fig. 5 of the original publication}. 
\textbf{b,} Corresponding quantitative analysis results generated by our framework.
}
\label{fig:paper4}
\end{figure}

EM-Paper was constructed to evaluate whether UniEM can reproduce
segmentation-derived quantitative measurements reported in published
electron microscopy studies. The benchmark contains 20 published
studies and 601 electron micrographs. A total of 147 evaluation metrics
were collected, including 133 morphology-related quantitative metrics,
eight conclusion-level metrics derived from distributions or trends,
and six segmentation metrics such as IoU, AP, Dice similarity
coefficient (DSC), and panoptic quality (PQ).

For a scalar reference value $y_i$ reported in the original study and
the corresponding value $\hat{y}_i$ reproduced by UniEM, the relative
error was calculated as

\begin{equation}
e_i =
\frac{|\hat{y}_i-y_i|}
{\max(|y_i|,\epsilon)},
\end{equation}

where $\epsilon$ is a small constant used to avoid division by zero.
A scalar measurement was considered consistent with the published
result when $e_i < 0.25$. For results reported primarily as
distributions or qualitative trends, agreement was assessed according
to whether the reproduced analysis preserved the principal
distributional pattern or scientific conclusion of the original
study.

Tab.~\ref{tab:em_paper_details} summarizes the composition and
evaluation results of the 20 studies. Metric groups measured under
multiple experimental conditions are reported together to keep the
table concise. Overall, 119 of the 147 metrics were consistent with
the corresponding published analyses, giving an agreement rate of
80.95\%.


\setlength{\tabcolsep}{3pt}
\renewcommand{\arraystretch}{1.15}

\begin{longtable}{
@{}
>{\raggedright\arraybackslash}p{0.42\textwidth}
>{\centering\arraybackslash}p{0.105\textwidth}
>{\centering\arraybackslash}p{0.105\textwidth}
>{\centering\arraybackslash}p{0.105\textwidth}
>{\centering\arraybackslash}p{0.105\textwidth}
@{}
}

\caption{
Detailed composition and evaluation results of benchmark EM-Paper.
$N_{\mathrm{morph}}$, $N_{\mathrm{conc}}$, and $N_{\mathrm{seg}}$
denote the numbers of morphology-related quantitative metrics,
conclusion-level metrics, and segmentation metrics such as IoU and AP, respectively.
}
\label{tab:em_paper_details}
\\

\toprule
\textbf{Study} &
\textbf{Images} &
$\mathbf{N_{\mathrm{morph}}}$ &
$\mathbf{N_{\mathrm{conc}}}$ &
$\mathbf{N_{\mathrm{seg}}}$ \\
\midrule
\endfirsthead

\multicolumn{5}{c}{\textbf{Table~\ref{tab:em_paper_details} continued}}\\
\toprule
\textbf{Study} &
\textbf{Images} &
$\mathbf{N_{\mathrm{morph}}}$ &
$\mathbf{N_{\mathrm{conc}}}$ &
$\mathbf{N_{\mathrm{seg}}}$ \\
\midrule
\endhead

\midrule
\multicolumn{5}{r}{\textit{Continued on next page}}\\
\endfoot

\bottomrule
\endlastfoot

Cho \textit{et al.}~\cite{paper1} &
50 & 30 & 0 & 1 \\[-1mm]

\multicolumn{5}{@{}p{0.98\textwidth}@{}}{
\textit{Details:}
Edge length ($n=10$), circularity ($n=10$), and face convexity
($n=10$), together with one segmentation metric.
Agreement: 31/31.
} \\
\addlinespace[3pt]

\midrule

Monteiro \textit{et al.}~\cite{paper2} &
30 & 11 & 0 & 0 \\[-1mm]

\multicolumn{5}{@{}p{0.98\textwidth}@{}}{
\textit{Details:}
Eleven particle-morphology measurements, including spherical-particle
diameter and descriptors of bilobed and trilobed particles, such as
lobe diameter, central angle, and centre-to-lobe distance.
Agreement: 8/11.
} \\
\addlinespace[3pt]

\midrule

Price \textit{et al.}~\cite{paper3} &
132 & 9 & 0 & 1 \\[-1mm]

\multicolumn{5}{@{}p{0.98\textwidth}@{}}{
\textit{Details:}
Area, convex area, major-axis length, minor-axis length, eccentricity,
equivalent diameter, Feret diameter, perimeter, and solidity,
together with one segmentation metric.
Agreement: 10/10.
} \\
\addlinespace[3pt]

\midrule

Ferji \textit{et al.}~\cite{paper4} &
11 & 3 & 0 & 0 \\[-1mm]

\multicolumn{5}{@{}p{0.98\textwidth}@{}}{
\textit{Details:}
Three particle-size measurements: TMCV, MCV, and $V$.
The evaluated images were obtained from the same data source and
followed the same metric definitions as the source study, although
they were not identical image samples.
Agreement: 2/3.
} \\
\addlinespace[3pt]

\midrule

Hirabayashi \textit{et al.}~\cite{paper5} &
100 & 1 & 0 & 1 \\[-1mm]

\multicolumn{5}{@{}p{0.98\textwidth}@{}}{
\textit{Details:}
Positive-phase area fraction and one segmentation metric.
The evaluated images were sampled from the approximately
1,000-image public dataset.
Agreement: 2/2.
} \\
\addlinespace[3pt]

\midrule

Gu \textit{et al.}~\cite{paper6} &
1 & 7 & 0 & 0 \\[-1mm]

\multicolumn{5}{@{}p{0.98\textwidth}@{}}{
\textit{Details:}
Mean equivalent circular diameter, particle-size dispersion
$\sigma$, solidity, convexity, eccentricity, aspect ratio,
and circularity.
Agreement: 6/7.
} \\
\addlinespace[3pt]

\midrule

Possart \textit{et al.}~\cite{paper7} &
80 & 0 & 0 & 3 \\[-1mm]

\multicolumn{5}{@{}p{0.98\textwidth}@{}}{
\textit{Details:}
Three segmentation-performance metrics: Dice similarity coefficient
(DSC), AP$_{50}$, and panoptic quality (PQ).
Agreement: 2/3.
} \\
\addlinespace[3pt]

\midrule

Nandishwara \textit{et al.}~\cite{paper8} &
161 & 0 & 4 & 0 \\[-1mm]

\multicolumn{5}{@{}p{0.98\textwidth}@{}}{
\textit{Details:}
Four distribution-level conclusions. Agreement was evaluated according
to whether the reproduced histograms retained the principal
distributional patterns and trends reported in the source study.
Agreement: 4/4.
} \\
\addlinespace[3pt]

\midrule

Song \textit{et al.}~\cite{paper9} &
1 & 4 & 0 & 0 \\[-1mm]

\multicolumn{5}{@{}p{0.98\textwidth}@{}}{
\textit{Details:}
Four particle-morphology measurements derived from the particle-size
distribution and near-spherical morphology, including mean particle
size, $D_{50}$, and $D_{90}$.
Agreement: 4/4.
} \\
\addlinespace[3pt]

\midrule

Wu \textit{et al.}~\cite{paper10} &
4 & 16 & 0 & 0 \\[-1mm]

\multicolumn{5}{@{}p{0.98\textwidth}@{}}{
\textit{Details:}
Sixteen measurements covering particle size, aspect ratio, and PVDF
coating-layer thickness. Small surface fragments identified as
independent instances may decrease the reproduced number-averaged
particle size.
Agreement: 12/16.
} \\
\addlinespace[3pt]

\midrule

Bidulsk{\`y} \textit{et al.}~\cite{paper11} &
2 & 8 & 0 & 0 \\[-1mm]

\multicolumn{5}{@{}p{0.98\textwidth}@{}}{
\textit{Details:}
Eight pore-morphology measurements covering equivalent circular
diameter, aspect ratio, shape factor, and circularity under the
evaluated conditions. Porosity obtained from bulk density measurements
was excluded because it cannot be directly derived from the images.
Agreement: 3/8.
} \\
\addlinespace[3pt]

\midrule

Mohd \textit{et al.}~\cite{paper12} &
4 & 8 & 0 & 0 \\[-1mm]

\multicolumn{5}{@{}p{0.98\textwidth}@{}}{
\textit{Details:}
Eight measurements describing differences in particle size
($D_{50}$) and particle circularity or sphericity between virgin and
recycled powders.
Agreement: 8/8.
} \\
\addlinespace[3pt]

\midrule

Moon \textit{et al.}~\cite{paper13} &
4 & 8 & 0 & 0 \\[-1mm]

\multicolumn{5}{@{}p{0.98\textwidth}@{}}{
\textit{Details:}
Eight measurements describing cross-sectional pore-area fraction
and mean pore diameter under the evaluated experimental conditions.
Agreement: 3/8.
} \\
\addlinespace[3pt]

\midrule

Sprenger \textit{et al.}~\cite{paper14} &
1 & 2 & 0 & 0 \\[-1mm]

\multicolumn{5}{@{}p{0.98\textwidth}@{}}{
\textit{Details:}
Two particle-size statistics were used for direct comparison with
the published analysis, including characteristic particle size
and $D_{50}$.
Agreement: 2/2.
} \\
\addlinespace[3pt]

\midrule

Mikkelsen \textit{et al.}~\cite{paper15} &
1 & 2 & 0 & 0 \\[-1mm]

\multicolumn{5}{@{}p{0.98\textwidth}@{}}{
\textit{Details:}
Two quantitative descriptors derived from the cross-sectional
diameter distribution, including mean diameter and $D_{50}$.
Agreement: 2/2.
} \\
\addlinespace[3pt]

\midrule

Glaskova-Kuzmina \textit{et al.}~\cite{paper16} &
3 & 3 & 0 & 0 \\[-1mm]

\multicolumn{5}{@{}p{0.98\textwidth}@{}}{
\textit{Details:}
Three particle-diameter measurements corresponding to the three
evaluated electron micrographs.
Agreement: 3/3.
} \\
\addlinespace[3pt]

\midrule

Gyulai \textit{et al.}~\cite{paper17} &
5 & 15 & 0 & 0 \\[-1mm]

\multicolumn{5}{@{}p{0.98\textwidth}@{}}{
\textit{Details:}
Fifteen measurements of spherical agglomerates covering mean
particle size, aspect ratio, and roundness under different
experimental conditions.
Agreement: 10/15.
} \\
\addlinespace[3pt]

\midrule

Alabsi \textit{et al.}~\cite{paper18} &
6 & 6 & 0 & 0 \\[-1mm]

\multicolumn{5}{@{}p{0.98\textwidth}@{}}{
\textit{Details:}
Six particle-size measurements describing mean particle size and/or
the reported particle-size range in the evaluated micrographs.
Agreement: 3/6.
} \\
\addlinespace[3pt]

\midrule

Nakapraves \textit{et al.}~\cite{paper19} &
3 & 0 & 3 & 0 \\[-1mm]

\multicolumn{5}{@{}p{0.98\textwidth}@{}}{
\textit{Details:}
Three morphology-based classification conclusions derived from
descriptors such as aspect ratio, circularity, and convexity.
Agreement was assessed according to consistency with the
classification conclusions reported in the source study.
Agreement: 3/3.
} \\
\addlinespace[3pt]

\midrule

Keshavarz \textit{et al.}~\cite{paper20} &
2 & 0 & 1 & 0 \\[-1mm]

\multicolumn{5}{@{}p{0.98\textwidth}@{}}{
\textit{Details:}
One trend-level conclusion based on differences in particle-size and
aspect-ratio distributions, particle number density, and
particle-size-distribution width between the two particle populations.
Agreement: 1/1.
} \\
\addlinespace[3pt]

\midrule

\textbf{Total} &
\textbf{601} &
\textbf{133} &
\textbf{8} &
\textbf{6} \\[-1mm]

\multicolumn{5}{@{}p{0.98\textwidth}@{}}{
\textit{Overall result:}
119 of the 147 evaluation metrics were consistent with the
corresponding published analyses, corresponding to an overall
agreement rate of 80.95\%.
} \\

\end{longtable}

The remaining discrepancies should be interpreted in the context of
literature-based image analysis. In several studies, the available
electron micrographs were obtained from published figures rather than
from the original full-resolution microscopy data. Differences may
therefore arise from image downsampling, compression, graphical
annotations, scale bars, or incomplete reporting of the original
post-processing procedures. In addition, definitions of instance
boundaries and morphological measurements may differ among studies.
EM-Paper therefore evaluates whether a unified segmentation-based
pipeline can reproduce the principal quantitative measurements and
scientific trends reported in heterogeneous EM studies, rather than
requiring exact replication of every study-specific analysis pipeline.



\end{appendices}


\end{document}